\pdfoutput=1
\documentclass[3p,review,sort&compress]{elsarticle}

\usepackage{hyperref}
\usepackage{graphicx}
\usepackage{amsmath}
\usepackage{amssymb}
\usepackage{lineno}
\usepackage{subfig}
\usepackage{natbib}
\usepackage{mathtools}
\usepackage{bbm}
\usepackage{tikz} 
\usepackage{booktabs}
\usepackage{colortbl}
\usepackage{multirow}
\usepackage{algorithm}
\usepackage{algpseudocode}
\usepackage{tikz}
\usepackage{float}
\usetikzlibrary{shapes.geometric, arrows.meta, positioning, fit, backgrounds, calc}

\usepackage[T1]{fontenc}

\usepackage{glossaries}
\newacronym{fos}{FOS}{fractional-order system}
\newacronym{elbo}{ELBO}{evidence lower bound}
\newacronym{vb}{VB}{variational Bayes}
\newacronym{eis}{EIS}{electrochemical impedance spectroscopy}
\newacronym{drt}{DRT}{distribution of relaxation times}
\newacronym{ecm}{ECM}{equivalent circuit model}
\newacronym{sofc}{SOFC}{solid-oxide fuel cell}
\newacronym{soec}{SOEC}{solid-oxide electrolyser cell}
\newacronym{pem}{PEM}{proton exchange membrane}
\newacronym{uot}{UOT}{unbalanced optimal transport}
\newacronym{ot}{OT}{optimal transport}
\newacronym{cdf}{CDF}{cummulative distribution function}
\newacronym{pdf}{PDF}{probability density function}
\newacronym{cdrt}{CDRT}{cumulative distribution of relaxation times}
\newacronym{wd}{WD}{Wasserstein distance}
\newacronym{nn}{NN}{neural network}
\newacronym{cnn}{CNN}{convolutional neural network}
\newacronym{fcnn}{FCNN}{fully connected neural network}
\newacronym{dpp}{DNN}{deep neural network}
\newacronym{rf}{RF}{Receptive Field}
\newacronym{cae}{CAE}{convolutional autoencoder}
\newacronym{vae}{VAE}{variational autoencoder}
\newacronym{bigru}{BiGRU}{bidirectional gated recurrent unit}
\newacronym{soh}{SOH}{state of health}
\newacronym{icae}{ICAE}{improved convolution autoencoder}
\newacronym{tcn}{TCN}{temporal convolutional network}

\usepackage{tikz}
\usetikzlibrary{bayesnet}
\usetikzlibrary{decorations.pathreplacing}

\graphicspath{{../iwis_2025_cum_drt/}}

\begin{document}

\begin{frontmatter}

    \title{Large DRT Model: Brute-Force Deconvolution of Impedance Spectra}

    \author[addr1,addr3]{Pavle Boškoski}
    \ead{pavle.boskoski@ijs.si}

    \author[addr1,addr2]{Žan Gorenc}
    \ead{zan.gorenc@ijs.si}

    \author[addr1]{Žiga Gradišar}
    \ead{ziga.gradisar@ijs.si}

    \author[addr4]{Vanja Suboti\'{c}}
    \ead{vanja.subotic@tugraz.at}

    \address[addr1]{Jožef Stefan Institute, Jamova cesta 39, 1000 Ljubljana, Slovenia}
    \address[addr3]{Faculty of Information Studies in Novo mesto, Ljubljanska cesta 30, 8000 Novo mesto, Slovenia}
    \address[addr2]{Jožef Stefan International Postgraduate School, Jamova cesta 39, 1000 Ljubljana, Slovenia}
    \address[addr4]{Institute of Thermal Engineering, Graz University of Technology, Inffeldgasse 25/B, 8010 Graz, Austria}

    \begin{abstract}
        \Gls{eis} is the primary technique for the characterisation and condition monitoring of electrochemical systems.
        Its interpretation relies on representations such as \glspl{ecm} or the \gls{drt}, which require a circuit topology or a regularisation parameter chosen by the analyst.
        This work presents a physics-informed transformer encoder-decoder that estimates the \gls{drt} from an \gls{eis} spectrum of any length and on any frequency grid, with no parameter to tune per spectrum.
        A scale-agnostic normalisation by the ohmic and the polarisation resistance lets one pretrained model apply across technologies.
        The model is trained on about 17 million synthetic spectra from mixing five element families, with analytical \gls{drt} targets and realistic noise.
        Applied without fine-tuning to 2,050 measured spectra from five datasets of \gls{sofc}, \gls{soec}, \gls{pem} and battery systems, it reconstructs the spectra with a range-normalised error of 0.16 to 0.56\,\%.
        On the three datasets with a published result, this is lower than the error of convolutional networks fitted to each dataset.
        The encoder output is a vector of fixed size for any frequency grid, and it summarises the shape of the normalised spectrum.
        Its distance to a reference spectrum changes at the operational events and phase changes of long-term campaigns, and the predicted \gls{drt} over time shows at which frequencies a change arises.
        Peaks of the predicted \gls{drt} can guide the choice of an \gls{ecm} where the noise of the spectrum allows them to be resolved.
    \end{abstract}

    \begin{keyword}
        \glsdesc{drt} \sep \glsdesc{eis} \sep transformer neural networks \sep physics-informed machine learning \sep health monitoring \sep zero-shot generalisation
    \end{keyword}

\end{frontmatter}

\glsresetall

\section{Introduction}
Despite its diagnostic power, raw \gls{eis} data, typically presented as Nyquist or Bode plots, are challenging to interpret directly, particularly when identifying subtle degradation signatures.
Consequently, various post-processing techniques have been developed to transform impedance spectra into more interpretable representations.

\Glspl{ecm} fit impedance data to electrical circuits composed of resistors, capacitors, constant phase elements and other elements.
While providing physically meaningful parameters, \gls{ecm} requires manual circuit topology selection and can suffer from parameter non-uniqueness~\cite{fletcher1994tables}.
Furthermore, electrochemical systems can be described in lumped form as fractional-order systems. For such systems, no method determines the model structure from data, as subspace identification does for integer-order systems, so the circuit is chosen by the analyst~\cite{10.2139/ssrn.3277704, 10.1016/j.ijhydene.2016.07.056, 10.1016/0005-1098(94)90230-5}.

Alternatively, the \gls{drt} deconvolves impedance into a continuous distribution of time constants, effectively disentangling overlapping electrochemical processes~\cite{10.1021/ja01847a013, 10.1016/j.elecom.2025.108100}.
While often presented as assumption-free, standard \gls{drt} implementations implicitly assume a Voigt circuit structure and require the sensitive tuning of the regularisation parameter ($\lambda$) and of the basis functions used to discretise the distribution, both of which significantly bias the resulting distribution~\cite{boukamp2020distribution}.

Learning-based methods avoid tuning per spectrum, as the mapping is learned once from data.
Deep learning applied to \gls{eis} has shown progress in battery state-of-health estimation~\cite{zhang2022fast, wu2023transformer}.
However, existing approaches remain largely application-specific.
They require a fixed number of input points or are trained on data from a narrow range of systems.
Most operate as black-box predictors that bypass physically meaningful representations such as the \gls{drt}, so they offer no basis for root-cause analysis.
An exception is an earlier convolutional network that estimates the \gls{drt} and uses its latent vector to follow a system over time~\cite{gorenc2026cnn}.
It is, however, fitted to each dataset and needs a fixed frequency grid.

To address these limitations, this work proposes a physics-informed transformer encoder-decoder that estimates the \gls{drt} from an \gls{eis} spectrum of any length and on any frequency grid.
The model is applied zero-shot: measured spectra are processed by the pretrained network without fine-tuning or any fit to the target data.
A scale-agnostic preprocessing removes the ohmic and the polarisation resistance, so that one model applies across electrochemical technologies.
The model is trained on about 17 million synthetic spectra with analytical \gls{drt} targets.
The spectra are corrupted with proportional and absolute noise, outliers and low-frequency drift to resemble measured data.
Besides ZARC elements, the training spectra contain Havriliak-Negami, Gerischer and finite Warburg elements. These are not Voigt circuits, but each has a closed-form \gls{drt} under the Voigt kernel, which serves as the training target.
The model is applied without fine-tuning to measured \gls{sofc}, \gls{soec}, \gls{pem} and battery data.
Its encoder output, a vector of fixed size for any frequency grid, is used to follow changes of a system over time.

\paragraph{Key Contributions}
The primary contributions of this work are:
\begin{enumerate}
      \item \textbf{Transformer with a $\tau$-query readout}: An encoder processes \gls{eis} spectra of any length and frequency spacing, with a learned encoding of the frequency in place of the token position. Each of 343 relaxation-time bins queries the frequency tokens to form the \gls{drt} (Section~\ref{sec:architecture}).
      \item \textbf{Physics-informed loss}: An intensity-weighted error, gradient and peak-height matching and a KL shape term are combined with an \gls{eis} term that compares the impedance of the predicted \gls{drt} with the spectrum. None of the ten constants of the loss changes the results beyond the variation between seeds when it is changed tenfold (Section~\ref{sec:loss}).
      \item \textbf{Scale-agnostic preprocessing}: A reversible normalisation by the ohmic and the polarisation resistance lets one pretrained model apply to systems of any size and impedance range (Section~\ref{sec:preprocessing}).
      \item \textbf{Synthetic training corpus}: About 17 million spectra from five element families with analytical \gls{drt} targets, and a noise model with proportional and absolute noise, outliers and drift (Section~\ref{sec:synthetic}).
      \item \textbf{Monitoring over time}: The distance between the latent vectors of two spectra is a scalar measure of the change in the shape of the normalised spectrum. The change of the predicted \gls{drt} over time shows at which frequencies the change arises (Section~\ref{sec:latent} and \ref{sec:results_experimental}).
      \item \textbf{Zero-shot validation}: One pretrained model reconstructs five experimental datasets from \gls{sofc}, \gls{soec}, \gls{pem} and battery systems without fine-tuning. On the three datasets with a published result, its error is lower than that of \glspl{cnn} fitted to each dataset (Section~\ref{sec:results_experimental}).
      \item \textbf{Limits of resolution}: A two-ZARC test measures how close two processes can lie before they merge. A readout of the number of elements from the predicted \gls{drt} shows where the noise of the spectrum limits it (Section~\ref{sec:results_synthetic} and \ref{app:element_count}).
\end{enumerate}

\section{Related Work}
\label{sec:related}

General approaches to \gls{eis} interpretation can be organised into three categories:
\textit{representation methods} that transform raw spectra into interpretable forms,
\textit{statistical methods} for change detection and monitoring, and
\textit{learning-based methods} that leverage data-driven models for
prediction, classification, or representation learning.
Each is reviewed in turn, with the limitations that motivate this work.

\subsection{Representation Methods}
\subsubsection{Equivalent Circuit Models}
\Glspl{ecm} represent the most established approach to \gls{eis} interpretation,  modelling electrochemical systems as networks of idealised electrical components: resistors, capacitors, inductors, and constant phase elements~\cite{barsoukov2005impedance, orazem2008electrochemical}.

Despite widespread adoption, \gls{ecm} fitting faces a fundamental limitation: the circuit topology must be chosen before the fit.
For integer-order linear systems, subspace identification methods (e.g., N4SID) determine the model structure from data~\cite{10.1016/0005-1098(94)90230-5}, but no equivalent method exists for fractional-order systems~\cite{10.2139/ssrn.3277704}.
Candidate circuits are therefore proposed from physical intuition or by trial and error, and model selection can only rank the proposed candidates.
The general problems of \gls{ecm} fitting then apply: for systems with multiple overlapping processes, topologically distinct circuits may fit the data equally well, yet yield contradictory mechanistic interpretations~\cite{fletcher1994tables, ciucci2015analysis}.
This structural identifiability problem, determining \textit{which} circuit and not merely \textit{which parameters}, remains open.
It limits the use of \glspl{ecm} to well-characterised systems with known dominant processes.

\subsubsection{Distribution of Relaxation Times}
The \gls{drt} offers an alternative approach to \gls{eis} interpretation by deconvolving impedance spectra into a continuous distribution of time constants, effectively separating overlapping electrochemical processes without explicit
circuit specification~\cite{ciucci2015analysis, wan2015influence}.
Rather than fitting discrete circuit elements, the \gls{drt} recovers a distribution $\gamma(\ln\tau)$ satisfying
\begin{equation}
    Z(\omega) = R_s + R_{pol} \int_{-\infty}^{\infty} \frac{\gamma(\ln\tau)}{1 + j\omega\tau} \, d\ln\tau,
    \label{eq:voigt_integral}
\end{equation}
normalised such that $\int \gamma(\ln\tau) \, d\ln\tau = 1$.
Peaks in $\gamma$ correspond to dominant relaxation processes.
This representation has proven valuable for condition monitoring and degradation analysis in solid oxide cells~\cite{hauch2025longterm, mutter2026benchmark}.

Despite being frequently characterised as ``model-free,'' \gls{drt} implicitly assumes a Voigt circuit structure, an infinite series of parallel RC elements~\cite{orazem2025drt_limitations}.
This assumption constrains the recoverable distributions: systems exhibiting non-Voigt behaviour, such as blocking diffusion or inductive loops, cannot be fully represented.
For elements beyond the ideal RQ, the \gls{drt} need not be a function: it is singular for the Gerischer element and a series of Dirac deltas for finite Warburg elements.
Closed forms can be derived~\cite{10.1016/j.elecom.2025.108100, boukamp2018dfrt}, but they require careful treatment of the transformation from impedance to distribution.

Practical application introduces additional challenges.
The deconvolution constitutes an ill-posed inverse problem requiring regularisation, typically Tikhonov-based, controlled by a hyperparameter $\lambda$~\cite{ciucci2015analysis}.
The choice of $\lambda$ significantly influences the recovered distribution: excessive regularisation suppresses genuine peaks, while insufficient regularisation amplifies noise into spurious features.
Recent work has proposed frameworks for systematic \gls{drt} comparison, including cumulative distributions
and optimal transport metrics, to address the sensitivity of results to
methodological choices~\cite{gradisar2026uot}.
Nevertheless, robust automated selection of regularisation parameters remains an open problem, limiting \gls{drt} applicability in automated monitoring pipelines where manual tuning is impractical.

\subsection{Statistical Methods}
Statistical methods detect changes in the impedance spectrum by hypothesis testing~\cite{boskoski2024phm, stepancic2019fault}.
Broadband excitation, such as the FastEIS technique~\cite{boskoski2017fasteis} with discrete random binary sequences, gives many spectra in a short time and thus the distribution of the impedance at each frequency, but the tests apply equally to repeated sine-wave measurements.
They identify statistically significant changes at specific frequencies, which enables fault detection without \gls{ecm} fitting or \gls{drt} deconvolution.
The frequencies at which a change is significant can be related to the physical processes active in that range, as the elements of an \gls{ecm} or the peaks of a \gls{drt} are.
Each process affects the impedance over a wide frequency range, so overlapping processes are not separated and the size of each contribution is not quantified.
In this sense, they are a parallel method to the approach of this work.
Here, the frequency-resolved Kullback-Leibler divergence~\cite{boskoski2024phm} serves as a reference in the operating condition study (Section~\ref{sec:results_experimental}).

\subsection{Learning-Based Methods}
The application of deep learning to \gls{eis} has undergone a rapid evolution, shifting from simple multi-layer perceptrons to sophisticated attention-based and generative architectures.
Recent efforts have successfully deployed Transformer models as end-to-end regressors for battery state estimation, achieving high accuracy in state-of-health and capacity prediction for specific lithium-ion chemistries~\cite{10.1016/j.energy.2023.128461, 10.1016/j.ensm.2025.104738, 10.1016/j.etran.2025.100471}.
While effective, these models typically operate as black-box predictors, mapping impedance directly to scalar metrics without extracting the underlying physical dynamics necessary for root-cause failure analysis.

To address this lack of transparency, a new branch of physics-guided models has emerged.
Physics-informed neural networks include the electrochemical governing equations in the learning process~\cite{10.3390/batteries11120446}.
However, such approaches are often ``locked'' to specific chemical models (e.g., P2D or single-particle models), limiting their utility to the chemistries for which those equations were derived.
Parallel to this, generative approaches such as Diffusion-based models~\cite{10.1038/s41467-026-69321-3} have demonstrated remarkable capabilities in data denoising and reconstruction, yet they remain focused on signal fidelity rather than the extraction of interpretable diagnostic features.

In contrast, the framework of this work estimates a \gls{drt} and reconstructs the impedance from it. As the \gls{drt} is non-negative, the reconstruction is Kramers-Kronig consistent by construction.
Unlike physics-informed works that rely on chemistry-specific differential equations, it uses a chemistry-independent $R_s/R_{pol}$ normalisation and about 17 million synthetic spectra.
One pretrained model thus applies without fine-tuning to \gls{sofc}, \gls{soec}, \gls{pem} and battery systems.
\tablename~\ref{tab:taxonomy_detailed} summarises how this approach differs from the current state of the art.

\begin{table}[ht]
    \centering
    \caption{Taxonomy of learning-based EIS methods and their distinguishing characteristics.}
    \label{tab:taxonomy_detailed}
    \small
    \begin{tabular}{>{\raggedright\arraybackslash}p{2.9cm} >{\raggedright\arraybackslash}p{3.9cm} >{\raggedright\arraybackslash}p{3.9cm} >{\raggedright\arraybackslash}p{3.9cm}}
        \toprule
                                                                                                                                                                                            & \multicolumn{1}{c}{\textbf{Task-Oriented}} & \multicolumn{1}{c}{\textbf{Model-Based /}}          & \multicolumn{1}{c}{\textbf{DRT with Latent}} \\
                                                                                                                                                                                            & \multicolumn{1}{c}{\textbf{Predictors}}    & \multicolumn{1}{c}{\textbf{Reconstruction Methods}} & \multicolumn{1}{c}{\textbf{Representations}} \\
        \midrule
        \textbf{Representative works}                                                                                                                                      &
        \cite{10.1016/j.energy.2023.128461, 10.1016/j.ensm.2025.104738, 10.1016/j.etran.2025.100471, 10.1109/MetroXRAINE58569.2023.10405626, 10.3390/en18205439, 10.1016/j.est.2025.119754} &
        \cite{10.1021/acsami.5c12385, 10.1149/1945-7111/acd8fb, 10.3390/batteries11120446, 10.1038/s41467-026-69321-3}                                                                      &
        \textbf{This work}                                                                                                                                                                                                                                                                                                                    \\
        \addlinespace[0.3em]
        \textbf{Primary output}                                                                                                                                            &
        SOH, SOC, RUL                                                                                                                                                                       &
        ECM parameters / denoised EIS                                                                                                                                                       &
        DRT + latent vector of the spectrum                                                                                                                                                                                                                                                                                                   \\
        \addlinespace[0.3em]
        \textbf{Physical structure}                                                                                                                                        &
        Weak or task-level only                                                                                                                                                             &
        Explicit model constraints                                                                                                                                                          &
        DRT supervision + impedance consistency                                                                                                                                                                                                                                                                                               \\
        \addlinespace[0.3em]
        \textbf{Input flexibility}                                                                                                                                         &
        Usually fixed-domain / fixed-chemistry                                                                                                                                              &
        Often method- or topology-constrained                                                                                                                                               &
        Variable-length / cross-technology                                                                                                                                                                                                                                                                                                    \\
        \addlinespace[0.3em]
        \textbf{Transfer behaviour}                                                                                                                                        &
        Usually domain-specific                                                                                                                                                             &
        Often chemistry- or formulation-specific                                                                                                                                            &
        Zero-shot across tested technologies ($R_s/R_{pol}$ norm.)                                                                                                                                                                                                                                                                            \\
        \addlinespace[0.3em]
        \textbf{Diagnostic value}                                                                                                                                          &
        Scalar or class prediction                                                                                                                                                          &
        Parameter-space interpretation                                                                                                                                                      &
        \gls{drt} change over time and latent distance                                                                                                                                                                                                                                                                                           \\
        \bottomrule
    \end{tabular}
\end{table}

\section{Methodology}
\label{sec:methodology}

The framework has five components.

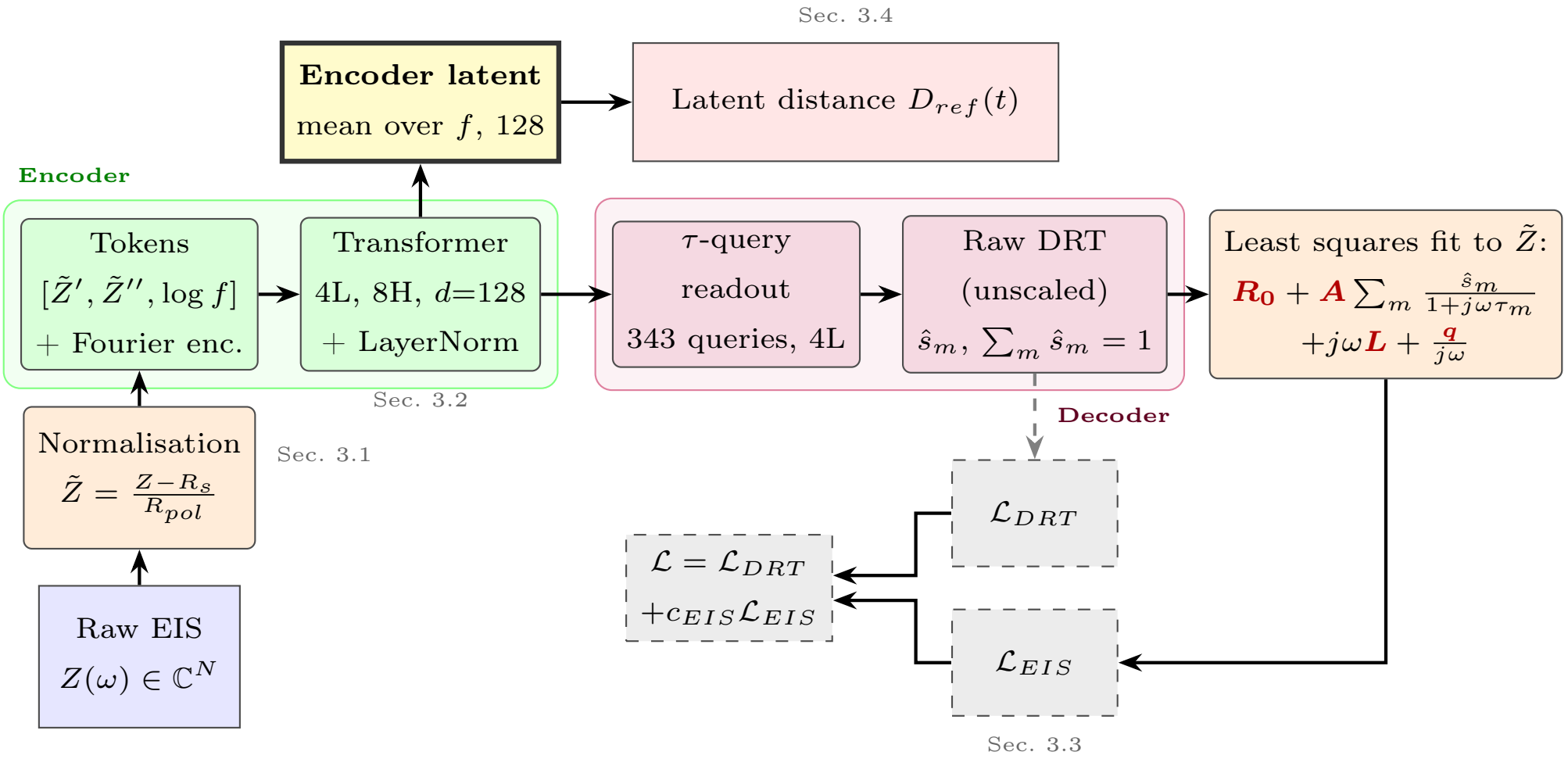
\begin{figure}[ht]
    \centering
    \begin{tikzpicture}[
        input/.style={rectangle, draw=black!70, fill=blue!10, minimum width=1.7cm, minimum height=1.2cm, align=center, font=\scriptsize},
        process/.style={rectangle, draw=black!70, fill=orange!15, minimum width=1.7cm, minimum height=1.2cm, align=center, font=\scriptsize, rounded corners=2pt},
        encoder/.style={rectangle, draw=black!70, fill=green!15, minimum width=1.7cm, minimum height=1.2cm, align=center, font=\scriptsize, rounded corners=2pt},
        latent/.style={rectangle, draw=black!80, fill=yellow!25, minimum width=1.7cm, minimum height=1.0cm, align=center, font=\scriptsize, line width=1.2pt},
        decoder/.style={rectangle, draw=black!70, fill=purple!15, minimum width=1.7cm, minimum height=1.2cm, align=center, font=\scriptsize, rounded corners=2pt},
        output/.style={rectangle, draw=black!70, fill=red!10, minimum width=1.7cm, minimum height=1.0cm, align=center, font=\scriptsize},
        loss/.style={rectangle, draw=black!70, fill=gray!15, minimum width=1.4cm, minimum height=0.9cm, align=center, font=\scriptsize, dashed},
        arrow/.style={-{Stealth[length=2mm]}, thick},
        dashedarrow/.style={-{Stealth[length=2mm]}, thick, dashed, gray},
        label/.style={font=\tiny, text=black!60},
        ]

        \node[input] (raw) {Raw EIS\\$Z(\omega) \in \mathbb{C}^N$};
        \node[process, above=0.3cm of raw] (norm) {Normalisation\\$\tilde{Z} = \frac{Z - R_s}{R_{pol}}$};
        \node[encoder, above=0.3cm of norm] (stem) {Tokens\\$[\tilde{Z}', \tilde{Z}'', \log f]$\\+ Fourier enc.};
        \node[encoder, right=0.35cm of stem] (transformer) {Transformer\\4L, 8H, $d{=}128$\\+ LayerNorm};
        \node[decoder, right=0.6cm of transformer] (readout) {$\tau$-query\\readout\\343 queries, 4L};
        \node[decoder, right=0.35cm of readout] (shape) {Raw DRT\\(unscaled)\\$\hat{s}_m$, $\sum_m \hat{s}_m = 1$};
            \node[process, right=0.35cm of shape] (ls) {Least squares fit to $\tilde{Z}$:\\${\color{red!70!black}\boldsymbol{R_0}} + {\color{red!70!black}\boldsymbol{A}} \sum_m \frac{\hat{s}_m}{1 + j\omega\tau_m}$\\$+ j\omega {\color{red!70!black}\boldsymbol{L}} + \frac{{\color{red!70!black}\boldsymbol{q}}}{j\omega}$};

        \node[latent, above=0.45cm of transformer] (enclat) {\textbf{Encoder latent}\\mean over $f$, 128};
        \node[output, right=0.6cm of enclat, minimum width=3.6cm] (diag) {Latent distance $D_{ref}(t)$};

        \node[loss, yshift=-3mm] (drtloss) at (shape |- norm) {$\mathcal{L}_{DRT}$};
        \node[loss, below=0.35cm of drtloss] (physloss) {$\mathcal{L}_{EIS}$};
        \node[loss, left=1.0cm of $(physloss.west)!0.5!(drtloss.west)$, anchor=east] (total) {$\mathcal{L} = \mathcal{L}_{DRT}$\\$+ c_{EIS}\mathcal{L}_{EIS}$};

        \draw[arrow] (raw) -- (norm);
        \draw[arrow] (norm) -- (stem);
        \draw[arrow] (stem) -- (transformer);
        \draw[arrow] (transformer) -- (readout);
        \draw[arrow] (readout) -- (shape);
        \draw[arrow] (shape) -- (ls);
        \draw[arrow] (transformer) -- (enclat);
        \draw[arrow] (enclat) -- (diag);
        \draw[arrow] (ls.south) |- (physloss.east);
        \draw[dashedarrow] (shape) -- (drtloss);
        \draw[arrow] (drtloss.west) -- ++(-3mm,0) |- ([yshift=3pt]total.east);
        \draw[arrow] (physloss.west) -- ++(-3mm,0) |- ([yshift=-3pt]total.east);

        \node[label, right=0.05cm of norm, yshift=2mm] {Sec.~\ref{sec:preprocessing}};
        \node[label, below=0.05cm of transformer] {Sec.~\ref{sec:architecture}};
        \node[label, above=0.05cm of diag] {Sec.~\ref{sec:latent}};
        \node[label, below=0.05cm of physloss] {Sec.~\ref{sec:loss}};

        \begin{scope}[on background layer]
            \node[fit=(stem)(transformer), draw=green!50, fill=green!5, rounded corners=4pt, inner sep=4pt] (encbox) {};
            \node[above=0.02cm of encbox.north west, anchor=south west, font=\tiny\bfseries, text=green!50!black] {Encoder};
            \node[fit=(readout)(shape), draw=purple!50, fill=purple!5, rounded corners=4pt, inner sep=4pt] (decbox) {};
            \node[below=0.02cm of decbox.south east, anchor=north east, font=\tiny\bfseries, text=purple!50!black] {Decoder};
        \end{scope}

    \end{tikzpicture}
    \caption{Overview of the proposed methodology. Raw \gls{eis} is normalised to remove scale dependence (Sec.~\ref{sec:preprocessing}). Each frequency point becomes a token $[\tilde{Z}', \tilde{Z}'', \log f]$. A transformer encoder relates all frequencies to each other (Sec.~\ref{sec:architecture}). In the $\tau$-query readout (a transformer decoder), each of the 343 relaxation-time bins is a learned query that attends to the frequency tokens. Together they give the raw, unscaled \gls{drt} $\hat{s}$. Linear least squares fits $\hat{s}$ to the input spectrum and gives the area $A$, series offset $R_0$, inductance $L$ and series capacitance term $q$ (in red). The fitted spectrum enters the physics-informed loss (Sec.~\ref{sec:loss}). The encoder latent (mean over frequency) gives a latent distance $D_{ref}(t)$. The encoder tokens before the mean show where in the spectrum the representation changes (Sec.~\ref{sec:latent}).}
    \label{fig:methodology_overview}
\end{figure}

First, a scale-agnostic preprocessing transformation normalises ohmic offset and polarisation resistance, enabling a single model to generalise across electrochemical technologies without retraining (Section~\ref{sec:preprocessing}).
Second, a transformer encoder relates the points of a spectrum of any length and frequency grid, and a decoder reads the \gls{drt} out on a fixed grid of relaxation times (Section~\ref{sec:architecture}).
Third, the impedance reconstructed from the predicted \gls{drt} is Kramers-Kronig consistent by construction, and a physics-informed loss compares it with the spectrum (Section~\ref{sec:loss}).
Fourth, training on $\sim$17 million synthetic \gls{eis}-\gls{drt} pairs from five element families with analytical ground truth circumvents the regularisation bias inherent in traditional deconvolution methods (Section~\ref{sec:synthetic}).
Finally, the encoder output serves as a latent representation of the spectrum that follows changes of a system over time (Section~\ref{sec:latent}).
Figure~\ref{fig:methodology_overview} illustrates the complete pipeline
from raw \gls{eis} measurement to diagnostic output.

\subsection{Scale-Agnostic Preprocessing}
\label{sec:preprocessing}

A fundamental obstacle to cross-technology generalisation is the vast range of impedance magnitudes across electrochemical systems: lithium-ion battery cells may exhibit milliohm-scale impedance, solid oxide cells operate in the ohm range, and electrochemical sensors can reach kiloohms.
Models trained on one scale fail when applied to another, necessitating retraining or fine-tuning for each new application domain. Existing learning-based approaches share this limitation~\cite{10.1016/j.ensm.2025.104738, 10.1016/j.etran.2025.100471}.

A normalisation maps any \gls{eis} spectrum to a canonical form.
Given a complex impedance spectrum $Z(\omega) = Z'(\omega) + jZ''(\omega)$ measured at $N$ frequencies, the ohmic resistance $R_s$ and the polarisation resistance $R_{pol}$ are estimated directly from the data.
Since only a finite frequency window is measured, the high- and low-frequency limits of $Z'$ are replaced by the extremes of the measured real part over the capacitive points ($Z''(\omega_i) < 0$), so that an inductive high-frequency tail is excluded:
\begin{equation}
    R_s = \min_{i:\,Z''(\omega_i) < 0} Z'(\omega_i), \qquad
    R_{pol} = \max_{i:\,Z''(\omega_i) < 0} Z'(\omega_i) - R_s.
    \label{eq:rs_rpol}
\end{equation}

The normalised impedance is computed as:
\begin{equation}
    \tilde{Z}(\omega) = \frac{Z(\omega) - R_s}{R_{pol}} =
    \frac{Z'(\omega) - R_s}{R_{pol}} + j\frac{Z''(\omega)}{R_{pol}}
    \label{eq:normalization}
\end{equation}
This transformation yields a spectrum where $\tilde{Z}'$ spans approximately $[0, 1]$ and $\tilde{Z}''$ is scaled proportionally.
Spectra with a low-frequency capacitive tail, such as blocking electrodes or reflective diffusion, have no finite low-frequency limit. For them, $R_{pol}$ is the measured range, and the tail is represented by a series term $q/(j\omega)$ that the model estimates alongside the \gls{drt} (Section~\ref{sec:architecture}).

\paragraph{Invariance of DRT Shape}
The following derivation shows that this normalisation preserves the shape of the \gls{drt} and changes only its amplitude.
Applying the normalisation~\eqref{eq:normalization} to the Voigt integral~\eqref{eq:voigt_integral}:
\begin{align}
    \tilde{Z}(\omega) & = \frac{Z(\omega) - R_s}{R_{pol}} \nonumber                                                                                                  \\
                      & = \frac{1}{R_{pol}} \left( R_s + R_{pol} \int_{-\infty}^{\infty} \frac{\gamma(\ln\tau)}{1 + j\omega\tau} \, d\ln\tau - R_s \right) \nonumber \\
                      & = \int_{-\infty}^{\infty} \frac{\gamma(\ln\tau)}{1 + j\omega\tau} \, d\ln\tau
    \label{eq:normalized_voigt}
\end{align}
The ohmic resistance $R_s$ cancels exactly, and the polarisation resistance $R_{pol}$ factors out of the integral.
The normalised impedance $\tilde{Z}(\omega)$ thus corresponds to a \gls{drt} with identical shape $\gamma(\ln\tau)$ and approximately unit total area. The area is exactly one only when the estimates~\eqref{eq:rs_rpol} equal the true limits.
Exact unit area is not required: the normalisation only brings spectra of any scale to a common range, and the area is refitted to the measured spectrum at the end (Section~\ref{sec:architecture}).

The normalisation therefore keeps the peak positions $\tau_i$ and the relative peak heights, which give the share of each process in the polarisation.
Only the absolute scale is removed at the input. It is restored at the end, by the refitted area and the stored $R_s$ and $R_{pol}$.

The transformation is fully reversible: given the stored scaling factors $(R_s, R_{pol})$, the original impedance is recovered as $Z = \tilde{Z} \cdot R_{pol} + R_s$.
Similarly, the physical \gls{drt} with correct resistance units is obtained by scaling the normalised distribution: $\gamma_{phys}(\ln\tau) = R_{pol} \cdot \gamma(\ln\tau)$.
This enables quantitative resistance analysis when required for degradation quantification.

\subsection{Transformer Architecture}
\label{sec:architecture}

\paragraph{Input Representation}
The normalised \gls{eis} spectrum is represented as a sequence of $N$ triplets:
\begin{equation}
    \mathbf{X} = \left[ \tilde{Z}'(\omega_i), \tilde{Z}''(\omega_i), \log_{10} f_i \right]_{i=1}^{N} \in \mathbb{R}^{N \times 3}
    \label{eq:input_representation}
\end{equation}
Standard transformers add a positional encoding that gives the order of the tokens.
Here the frequency itself is encoded instead, so that each token carries its frequency rather than its position:
\begin{equation}
    \mathrm{PE}(x) = \left[ \sin(\mathbf{w}x + \mathbf{b}),\, \cos(\mathbf{w}x + \mathbf{b}) \right] \in \mathbb{R}^{d},
    \label{eq:fourier_encoding}
\end{equation}
where $\mathbf{w}, \mathbf{b} \in \mathbb{R}^{d/2}$ are learned and $x = \log_{10} f$, so that the sines and the cosines give $d$ values together.
As in the positional encoding of the original transformer~\cite{vaswani2017attention}, sines and cosines at several frequencies let attention compare two tokens by the difference of their positions, here the distance between their frequencies in decades. The frequencies $\mathbf{w}$ are learned rather than fixed.
This design choice accommodates the irregular frequency spacing common in experimental \gls{eis}, where measurements may be logarithmically distributed, adaptively sampled, or truncated at either end of the spectrum.

\paragraph{Local Feature Stem}
A one-dimensional convolutional layer with kernel size 5 extracts local spectral features:
\begin{equation}
    \mathbf{H}^{(0)} = \text{GELU}\left( \text{BatchNorm}\left( \text{Conv1D}_{3 \to d}(\mathbf{X}) \right) \right) + \mathrm{PE}(\log_{10} f) \in \mathbb{R}^{N \times d}
    \label{eq:stem}
\end{equation}
where $d = 128$ is the model dimension.
The convolution maps the three input values of each token to $d$ channels, followed by batch normalisation~\cite{ioffe2015batch} and the GELU activation~\cite{hendrycks2016gelu}.
The convolution captures local impedance gradients and curvature, which mark the onset and decay of individual relaxation processes in the \gls{drt}.

\paragraph{Transformer Encoder}
The core of the architecture is a stack of $L = 4$ transformer encoder layers with $H = 8$ attention heads:
\begin{equation}
    \mathbf{H}^{(l)} = \text{TransformerLayer}\left( \mathbf{H}^{(l-1)} \right), \quad l = 1, \ldots, L
    \label{eq:transformer_layers}
\end{equation}
Each layer applies multi-head self-attention followed by a position-wise feedforward network with expansion factor 4.
Each layer normalises its input before the attention and before the feedforward network (pre-normalisation).
A final layer normalisation is applied to the encoder output.

A process appears over a band of frequencies, and overlapping processes share frequencies. Self-attention lets every frequency token use information from all others, without a predefined equivalent circuit.

\paragraph{$\tau$-Query Readout}
The \gls{drt} is reconstructed on a fixed logarithmic grid of $M = 343$ relaxation times over $\tau \in [10^{-8}, 10^{4}]$~s (28.5 points per decade), that is, characteristic frequencies from about 16~MHz down to 16~$\mu$Hz.
This covers most of the frequency band feasible in real-world \gls{eis} experiments, and the tails of broad relaxations with characteristic frequencies anywhere in the measured band remain on the grid.
Each grid point $\tau_m$ is represented by a query vector
\begin{equation}
    \mathbf{q}_m = \mathrm{PE}\left( -\log_{10}(2\pi\tau_m) \right) + \mathbf{e}_m, \qquad m = 1, \ldots, M,
    \label{eq:tau_query}
\end{equation}
where $\mathbf{e}_m \in \mathbb{R}^{d}$ is a learned bin embedding and $\mathrm{PE}$ is the Fourier encoding of Eq.~\eqref{eq:fourier_encoding}, which is also applied to $\log_{10} f$ of the input tokens.
Because queries and frequency tokens share this encoding, the query of $\tau_m$ is placed at the frequency $f = 1/(2\pi\tau_m)$ on the same axis as the measured points, so it can read the frequencies around it regardless of which frequencies were measured.
The queries pass through four transformer decoder layers: self-attention among the $M$ queries relates neighbouring and distant relaxation times, and cross-attention to the encoder output $\mathbf{H}^{(L)}$ collects the impedance information relevant to each $\tau_m$:
\begin{equation}
    \mathbf{R} = \mathrm{Decoder}\left( \mathbf{q}_{1 \ldots M},\, \mathbf{H}^{(L)} \right) \in \mathbb{R}^{M \times d}
    \label{eq:tau_readout}
\end{equation}
A final layer normalisation follows the last decoder layer.
The decoder is not autoregressive: it computes all $M$ bins in one pass.
Its queries are the fixed $\tau$ grid points, not previously generated outputs, similar to the learned output queries of DETR~\cite{carion2020end} and Perceiver IO~\cite{jaegle2022perceiver}.
The rows of $\mathbf{R}$ are $\tau$-resolved features.

\paragraph{Output Head}
The network predicts only the shape of the \gls{drt}, i.e.\ the raw, unscaled \gls{drt} $\hat{s}$ that sums to one. Its area follows from the least-squares refit below.
One linear layer is applied to every row $\mathbf{r}_m$ of $\mathbf{R}$ and gives two values per bin, $z_m$ and $u_m$.
The shape is
\begin{equation}
    \hat{s}_m = \frac{\mathrm{softplus}(z_m / T_m)}{\sum_{k=1}^{M} \mathrm{softplus}(z_k / T_k)}, \qquad T_m = 0.01 + 0.99\,\sigma(u_m) \in [0.01, 1],
    \label{eq:shape}
\end{equation}
where $\sigma$ is the sigmoid function. The softplus makes the values non-negative, and the normalisation makes them sum to one.
The factor $1/T_m$ is a gain on $z_m$, set separately for every bin, which allows a bin to rise further above its surroundings.
The gain has no target of its own. It is trained through the losses together with the rest of the network.
To see whether the trained network uses the gain, $T_m$ was evaluated on the 84,615 spectra of the held-out grids (Section~\ref{sec:synthetic}).
Over all bins of all spectra, the median $T_m$ is 0.98, and 99\,\% of the values lie above 0.78.
At the peak bin of the 8,295 single-element spectra, where a gain would matter most, the median $T_m$ lies between 0.90 and 0.98 for every element type.
It does not depend on the width of the peak (Spearman correlation 0.10).
The trained network therefore leaves $T_m$ close to one and hardly uses the gain.
The softplus alone is enough: for negative $z_m$ it decays as $e^{z_m}$, so empty bins become orders of magnitude smaller than the peaks.
With $T_m = 1$, the largest bin of a single-element spectrum exceeds the smallest by a factor of $7 \times 10^3$ to $1.4 \times 10^5$ (median per element type).
The \gls{drt} on the grid is then $\hat{\gamma}_m = A\,\hat{s}_m / \Delta\ln\tau$, where $\Delta\ln\tau$ is the spacing of the $\tau$ grid, so that $\hat{s}_m$, the mass of bin $m$, becomes a density, and $A$ follows from the refit.

\paragraph{Least-Squares Refit}
Once the shape $\hat{s}$ is fixed, the normalised impedance is linear in the remaining unknowns:
\begin{equation}
    \tilde{Z}(\omega) = R_0 + A \sum_{m=1}^{M} \frac{\hat{s}_m}{1 + j\omega\tau_m} + j\omega L + \frac{q}{j\omega},
    \label{eq:refit}
\end{equation}
where $R_0$ is a series offset, $L$ an inductance and $q$ a series capacitance term, all in normalised units.
The inductance and the series capacitance are not removed from the input. They have no \gls{drt}, so the network does not predict them, and the refit accounts for them.
$R_0$ is not zero in general: $R_s$ in Eq.~\eqref{eq:rs_rpol} is the smallest measured real part, which exceeds the true series resistance when the fastest process is not complete at the highest measured frequency.
$A$, $R_0$, $L$ and $q$ are therefore fitted to the input spectrum by linear least squares, with $L \geq 0$ and $q \geq 0$.
The refit has no trainable weights, and it is the same during training and at inference.
In training, the reconstruction loss (Section~\ref{sec:loss}) uses the fitted $A$, $L$ and $q$, and its gradient reaches the shape through the least-squares solution.
The network therefore learns shapes that reconstruct the spectrum well after the refit, which is how they are used at inference.

\subsection{Physics-Informed Loss Function}
\label{sec:loss}

Training combines direct supervision of the predicted \gls{drt} with a physics-based consistency term:
\begin{equation}
    \mathcal{L} = \mathcal{L}_{DRT} + c_{EIS}\mathcal{L}_{EIS}
    \label{eq:total_loss}
\end{equation}
$\mathcal{L}_{DRT}$ compares the predicted shape $\hat{s}$ with the true shape.
$\mathcal{L}_{EIS}$ integrates the \gls{drt} back to impedance and compares it with the spectrum.
The terms are described below, and their weights in Section~\ref{sec:loss_weights}.
Both terms need the true \gls{drt} or the clean spectrum, so the loss is used only in training.

\subsubsection{Shape-Based DRT Loss}

The shape loss comprises four complementary terms:
\begin{equation}
    \mathcal{L}_{DRT} = c_{SE}\left(c_{MSE}\mathcal{L}_{MSE} + c_{grad}\mathcal{L}_{grad} + c_{height}\mathcal{L}_{height}\right) + c_{KL}\mathcal{L}_{KL}
    \label{eq:drt_loss}
\end{equation}
where $c_{SE}$ scales the three squared-error terms against the KL term (Section~\ref{sec:loss_weights}).

\paragraph{Intensity-Weighted MSE}
Standard mean squared error treats all \gls{drt} bins equally, causing the optimiser to focus on baseline regions at the expense of peaks.
An intensity-dependent weighting addresses this:
\begin{equation}
    \mathcal{L}_{MSE} = \frac{1}{M} \sum_{m=1}^{M} w_m \left( \hat{s}_m - s_m \right)^2, \quad w_m = 1 + g \ln\left(1 + \beta\, s_m / \max_k s_k \right)
    \label{eq:weighted_mse}
\end{equation}
where $s_m$ is the true shape, normalised like $\hat{s}$ to sum to one.
The peak gain $g = 40$ sets how much more the peak bins count than the empty bins.
The peak sharpness $\beta = 10$ sets how quickly the weight rises from the baseline towards the peaks.
Since $w_m \geq 1$, the baseline bins stay in the loss.
The logarithm lets the weight rise quickly above the baseline and then saturate, so that the highest peak does not dominate the loss.
The values of $g$ and $\beta$ were chosen during development. Changed tenfold, neither changes the results beyond the variation between seeds (Section~\ref{sec:loss_weights}).

\paragraph{Gradient Matching}
A common failure mode in \gls{drt} reconstruction is peak merging, where two adjacent peaks collapse into a single broad feature.
To preserve peak separation, differences in the first derivatives are penalised:
\begin{equation}
    \mathcal{L}_{grad} = \frac{1}{M-1} \sum_{m=1}^{M-1} \left( \Delta\hat{s}_m - \Delta s_m \right)^2, \quad \Delta s_m = s_{m+1} - s_m
    \label{eq:gradient_loss}
\end{equation}
This Sobolev-type regularisation encourages the model to match not only point values but also the slope of the distribution, preserving the distinct rising and falling edges of individual peaks.
The gradient term is switched off during the first $T_w = 500$ training steps (0.1\,\% of the training), as early predictions are far from the target and their differences carry little information.
Without the warm-up ($T_w = 0$), the results are the same within the variation between seeds.

\paragraph{Peak Height Matching}
Even with intensity weighting, peak amplitudes can be systematically underestimated.
The top-$k$ values are matched explicitly:
\begin{equation}
    \mathcal{L}_{height} = \frac{1}{k} \sum_{j=1}^{k} \left( \hat{s}_{(j)} - s_{(j)} \right)^2
    \label{eq:height_loss}
\end{equation}
where $s_{(j)}$ denotes the $j$-th largest value of the shape, and $k = 5$ is the number of matched values.
Sorting $\hat{s}$ and $s$ separately makes the term independent of where the largest values lie. It compares heights, and the positions are left to the other terms.
On the grid of 343 bins, the five largest values usually lie at the top of the highest peak, so the term mainly corrects the height of the dominant process.

\paragraph{Distributional Shape via KL Divergence}
The Kullback-Leibler divergence between the true and the predicted shape is also included:
\begin{equation}
    \mathcal{L}_{KL} = D_{KL}\left( s \,\|\, \hat{s} \right) = \sum_{m=1}^{M} s_m \log \frac{s_m}{\hat{s}_m}
    \label{eq:kl_loss}
\end{equation}
Both shapes sum to one, so the KL term compares them as distributions over the time constants.
The squared-error terms compare differences, while the KL term compares ratios, $\log(s_m/\hat{s}_m)$.
Through these ratios, a small value of $\hat{s}$ costs a lot wherever $s$ has mass, so the KL term penalises missed peaks also where $s$ is small.

\subsubsection{Physics-Based EIS Reconstruction Loss}

The second component integrates the predicted \gls{drt} back to impedance.
The reconstruction $\hat{Z}$ is Eq.~\eqref{eq:refit} with the fitted $A$, $L$ and $q$.
The offset $R_0$ is not fitted, as it is known for every training sample.
The part of the true \gls{drt} faster than the $\tau$ grid acts as a series resistance $R_{fast}$ at the measured frequencies (Section~\ref{sec:synthetic}).
In normalised units, the offset is therefore $R_0 = (R_{fast} - R_s)/R_{pol}$, with $R_s$ the estimate of Eq.~\eqref{eq:rs_rpol}.
It is compared with the clean, noise-free normalised spectrum $\tilde{Z}_{clean}$ of the training sample:
\begin{equation}
    \mathcal{L}_{EIS} = \frac{\sum_{n=1}^{N} \left( \hat{Z}'_n - \tilde{Z}'_{clean,n} \right)^2}{N \operatorname{Var}(\tilde{Z}'_{clean})} + \frac{\sum_{n=1}^{N} \left( \hat{Z}''_n - \tilde{Z}''_{clean,n} \right)^2}{N \operatorname{Var}(\tilde{Z}''_{clean})},
    \label{eq:eis_loss}
\end{equation}
where the variances are taken over the $N$ frequencies of the spectrum.
Dividing by the variance gives the real and the imaginary part equal weight, even when one of them varies much less than the other.

This physics-based term serves as a ``sanity check'' on the predicted \gls{drt}: even if the shape loss is minimised, the prediction is penalised if its reconstruction does not reproduce the spectrum.
The reconstruction is Kramers-Kronig consistent by construction, since it is a sum of relaxation terms $1/(1+j\omega\tau_m)$, an inductance and a capacitance. The loss therefore does not enforce Kramers-Kronig consistency, but the agreement of a consistent, non-negative \gls{drt} with the spectrum.

\subsubsection{Loss Weights and Their Sensitivity}
\label{sec:loss_weights}

The full loss combines the shape terms and the EIS term:
\begin{equation}
    \mathcal{L} = c_{SE}\left(c_{MSE}\mathcal{L}_{MSE} + c_{grad}\mathcal{L}_{grad} + c_{height}\mathcal{L}_{height}\right) + c_{KL}\mathcal{L}_{KL} + c_{EIS}\mathcal{L}_{EIS}
    \label{eq:full_loss}
\end{equation}
The global factor $c_{SE}$ multiplies the three squared-error terms, but not the KL term.
The loss has ten constants: $c_{SE}$, the five weights $c$, the peak gain $g$, the peak sharpness $\beta$, the number of matched heights $k$, and the warm-up length $T_w$.
Table~\ref{tab:loss_weights} lists the constants, their roles and the values tested in the sensitivity study below.

\begin{table}[t]
    \centering
    \caption{Constants of the loss. Each was changed alone, with all others at the used value.}
    \label{tab:loss_weights}
    \begin{tabular}{llcc}
        \toprule
        \textbf{Symbol} & \textbf{Role}                       & \textbf{Used} & \textbf{Tested} \\
        \midrule
        $c_{SE}$        & scale of the squared-error terms    & 1000          & 100, 10\,000    \\
        $c_{MSE}$       & weight of the weighted MSE          & 1             & 0.1, 10         \\
        $c_{grad}$      & weight of the gradient term         & 10            & 1, 100          \\
        $c_{height}$    & weight of the height term           & 0.5           & 0.05, 5         \\
        $c_{KL}$        & weight of the KL term               & 10            & 1, 100          \\
        $c_{EIS}$       & weight of the EIS term              & 0.1           & 0.01, 1$^{*}$   \\
        $g$             & peak gain of the MSE weight         & 40            & 4, 400          \\
        $\beta$         & peak sharpness of the MSE weight    & 10            & 1, 100          \\
        $k$             & number of matched heights           & 5             & 1, 20, 50       \\
        $T_w$           & warm-up of the gradient term, steps & 500           & 0, 5000         \\
        \bottomrule
    \end{tabular}
    \\[2pt]
    {\footnotesize $^{*}$The special case $c_{EIS} = 0$ is treated in the ablation study, Section~\ref{sec:ablation_eis}.}
\end{table}

To find out how much each constant matters, each was multiplied by 0.1 and by 10, with all other constants at their used values.
The exceptions are $k$ and $T_w$, tested at the values in Table~\ref{tab:loss_weights}.
Each variant is a full training run with the same data and number of steps as the used model, repeated with three seeds, that is, runs that differ only in the random initialisation of the weights and the order of the training batches.
The variants are compared with the six seeds of the used model on eight outputs, each the median over a synthetic set: the \gls{drt} error, the mean squared error of the predicted \gls{drt} against the true one, the relative \gls{eis} residual and the area error.
Only synthetic spectra were used, so that the measured data stay unseen.
No variant differs significantly from the used model in any output, and all ratios lie between 0.85 and 1.25 (\ref{app:sensitivity}).
So no constant changes the results beyond the variation between seeds, even when it is changed tenfold.
With three seeds per variant, smaller changes cannot be excluded: up to about 4\,\% in the \gls{drt} error and 30\,\% in the area error.

\paragraph{Balance of the Terms}
To see how the terms weigh against each other, they were evaluated for checkpoints of the used model, from step 1000 to the end of training, on 40 batches of the training data and 40 batches of the validation data.
In the median training batch, the KL term gives about 70\,\% of the shape loss at every stage of training.
The weighted MSE gives most of the rest, about 25\,\%. The height term gives 2 to 4\,\%, and the gradient term less than 1\,\%.
Since the KL term is outside $c_{SE}$, the factor $c_{SE}$ sets this balance. Yet $c_{SE} \times 0.1$ and $c_{SE} \times 10$ did not change the results beyond the variation between seeds.
The EIS term gives 1 to 2.5\,\% of the total loss in the median training batch.
Its distribution over batches is heavy-tailed: for the used model, in one validation batch in ten, it is more than ten times the shape loss.

\paragraph{Ablation of the EIS Term}
\label{sec:ablation_eis}
With $c_{EIS} = 0$, the network learns the shape from the \gls{drt} terms alone, and the least-squares refit is still used.
This variant was trained with the same six seeds as the used model.
No output differs on average, with ratios between 1.00 and 1.08.
Without the \gls{eis} term, the spread between seeds is larger in all eight outputs, up to three times in the residual on the test sets, but with six seeds this difference is not significant (\ref{app:sensitivity}).
Whether the \gls{eis} term makes training more consistent therefore cannot be decided.

\paragraph{Summary}
The loss has ten constants, but none of them changes the results beyond the variation between seeds when it is changed tenfold.
The results therefore do not depend on the exact choice of the values in Table~\ref{tab:loss_weights}.
The KL term dominates the loss in most batches, and the EIS term is small.
Removing the EIS term does not change the accuracy on average.

\subsection{Latent Space for Monitoring}
\label{sec:latent}

The network is trained to estimate the \gls{drt}, so its encoder output summarises the normalised spectrum that the readout needs.
The normalisation removes $R_s$ and $R_{pol}$ (Section~\ref{sec:preprocessing}).
The encoder output therefore follows changes in the shape of the spectrum, not in its resistances.

\paragraph{Latent Vector}
The encoder gives one token $\mathbf{h}(f_i) \in \mathbb{R}^{d}$ per measured frequency, with $d = 128$, taken after its final layer normalisation.
The latent vector of a spectrum is the mean of these tokens over frequency:
\begin{equation}
    \mathbf{z} = \frac{1}{N} \sum_{i=1}^{N} \mathbf{h}(f_i)
    \label{eq:latent_vector}
\end{equation}
Because it is a mean, $\mathbf{z}$ has the same size for any number of frequencies and any frequency grid.
The spectrum is normalised as for the \gls{drt} estimate (Section~\ref{sec:preprocessing}).

\paragraph{Latent Distance}
To follow a system over time, the latent vector of each spectrum is compared with that of a reference spectrum:
\begin{equation}
    D_{ref}(t) = \left\| \mathbf{z}_t - \mathbf{z}_{ref} \right\|_2
    \label{eq:health_distance}
\end{equation}
For both long campaigns, the reference is spectrum 10, counting from 0, as in the \gls{cnn} baseline~\cite{gorenc2026cnn}, which gives $D_{10}(t)$.
In the \gls{sofc} stack monitoring dataset (Section~\ref{sec:results_experimental}), \gls{eis} was recorded from the start to capture the run-in for a different study, and spectrum 10 is the spectrum after 60~h of operation, when the run-in is over.
In the degradation benchmark, it is the spectrum after 20~h.
As the input is normalised, the latent distance does not respond to the scale of the spectrum: a change of $R_s$ or $R_{pol}$ alone leaves it unchanged. Such changes are followed through the stored $R_s$ and $R_{pol}$.
The latent distance therefore measures change, not degradation.

Section~\ref{sec:results} applies the latent distance to measured data.

\subsection{Synthetic Training Corpus}
\label{sec:synthetic}

Measured \gls{eis} spectra come without a known \gls{drt}, and a \gls{drt} obtained by regularised deconvolution carries the bias of that method.
The network is therefore trained only on synthetic spectra of equivalent circuits, for which the \gls{drt} follows in closed form.
A spectrum is generated in four steps: a circuit is drawn, its \gls{drt} target is computed in closed form, its impedance is computed on one of 50 frequency grids, and noise is added.
Table~\ref{tab:generator} lists every drawn quantity, and Table~\ref{tab:datasets} the data sets built from them.

\paragraph{Circuit Model}
Each synthetic spectrum is the impedance of $K$ elements in series, with $K$ from 1 to 9, plus an inductance $L$ and, in some spectra, a series capacitor $C$:
\begin{equation}
    Z(\omega) = \sum_{k=1}^{K} R_k\, z_k(j\omega\tau_k) + j\omega L + \frac{1}{j\omega C},
    \label{eq:circuit_impedance}
\end{equation}
where $R_k$ is the resistance and $\tau_k$ the time constant of the $k$-th element.
Each element has one of five unit impedances, with $x = j\omega\tau$:
\begin{equation}
    \begin{aligned}
        z_{\mathrm{ZARC}}(x) & = \frac{1}{1 + x^{\alpha}},             &
        z_{\mathrm{HN}}(x)   & = \left(1 + x^{\alpha}\right)^{-\beta}, &
        z_{\mathrm{G}}(x)    & = \frac{1}{\sqrt{1 + x}},                     \\
        z_{\mathrm{WT}}(x)   & = \frac{\tanh\sqrt{x}}{\sqrt{x}},       &
        z_{\mathrm{WR}}(x)   & = \frac{\coth\sqrt{x}}{\sqrt{x}}.       &   &
    \end{aligned}
    \label{eq:unit_impedances}
\end{equation}
The subscripts denote the ZARC, Havriliak-Negami (HN), Gerischer (G), and transmissive (WT) and reflective (WR) finite Warburg elements. The exponent of the ZARC and HN elements is $\alpha$, and the asymmetry of the HN element is $\beta$.
The five types cover the common responses of electrochemical cells: charge transfer with distributed time constants (ZARC, and the asymmetric HN element), reaction coupled with diffusion (Gerischer), and diffusion through a finite layer with a transmissive or a blocking boundary (finite Warburg)~\cite{orazem2008electrochemical}.
Measured spectra combine several processes, so the types are mixed within one spectrum. The shares are given in Table~\ref{tab:generator}.
The reflective Warburg element ends in a capacitive branch at low frequencies, so it is always placed as the slowest element.
The semi-infinite Warburg element, $\sigma/\sqrt{j\omega}$, is not included: it has no finite polarisation resistance, and within the measured band it is approximated by a finite Warburg element with a time constant beyond the lowest measured frequency.
Without a series capacitor, the last term of Eq.~\eqref{eq:circuit_impedance} is zero.
The ohmic resistance $R_s$ is set to zero, because the normalisation removes it from every spectrum, measured or synthetic (Section~\ref{sec:preprocessing}).
A non-zero $R_s$ would change only the proportional noise, which scales with $|Z|$.

\begin{table}[t]
    \centering
    \footnotesize
    \caption{Drawn quantities of the synthetic spectra. log-$\mathcal{U}$: uniform in the logarithm.}
    \label{tab:generator}
    \begin{tabular}{p{3.4cm}p{8.2cm}p{3.4cm}}
        \toprule
        \textbf{Quantity} & \textbf{Distribution or value} & \textbf{Share of spectra} \\
        \midrule
        \multicolumn{3}{l}{\textit{Circuit}} \\
        Number of elements $K$ & 1 to 9, equal numbers per $K$ & all \\
        Element types & all ZARC & 30\,\% \\
                      & per element: ZARC 0.5, HN 0.2, G 0.1, WT 0.2 & 70\,\% \\
        Reflective Warburg & slowest element & 15\,\%, mixed only \\
        Series capacitor & $1/(2\pi f_{min} C) = x R_{tot}$, $x \sim \mathcal{U}(0.3, 3)$ & 5\,\%, mixed only \\
        Total resistance $R_{tot}$ & log-$\mathcal{U}(0.005, 6)~\Omega$, split by Eq.~\eqref{eq:r_partition} & all \\
        Time constants $\tau_k$ & Eq.~\eqref{eq:tau_sampling}, within $10^{-6}$ to $10^{2}$~s & all \\
        Exponent $\alpha$ & $\mathcal{U}(0.6, 0.95)$ ZARC, $\mathcal{U}(0.5, 0.95)$ HN & ZARC and HN \\
        Asymmetry $\beta$ & $\mathcal{U}(0.3, 1)$ & HN only \\
        Inductance $L$ & log-$\mathcal{U}(10^{-9}, 2 \cdot 10^{-5})$~H, otherwise $10^{-10}$~H & 60\,\% \\
        \midrule
        \multicolumn{3}{l}{\textit{Frequency grids (50, fixed)}} \\
        Wide (40) & $\log_{10} f_{min} \sim \mathcal{U}(-3, 0)$, $\log_{10} f_{max} \sim \mathcal{U}(3, 5)$ & \\
        Narrow (10) & $f_{min}$ from 3 to 100~mHz, $f_{max}$ from 300~Hz to 3~kHz & \\
        Points & $\mathcal{U}(50, 300)$, logarithmically spaced & \\
        \midrule
        \multicolumn{3}{l}{\textit{Noise, Eq.~\eqref{eq:noise_model}}} \\
        Proportional & $\sigma_0 \sim$ log-$\mathcal{U}(0.07, 1.2)\,\%$, $k \sim \mathcal{U}(0, 3)$ & all \\
        Absolute $\sigma_a$ & log-$\mathcal{U}(10^{-3}, 3 \cdot 10^{-2})\, R_{pol}$ & 60\,\% \\
        Outliers & 1 to 3\,\% of the points, shifted by 5 to 20 local $\sigma$ & 30\,\% \\
        Drift & Eq.~\eqref{eq:drift_noise}, $\xi \sim \mathcal{N}(1, 0.5^2)$ & 50\,\% \\
        \bottomrule
    \end{tabular}
\end{table}

\begin{figure}[t]
    \centering
    \includegraphics[width=\textwidth]{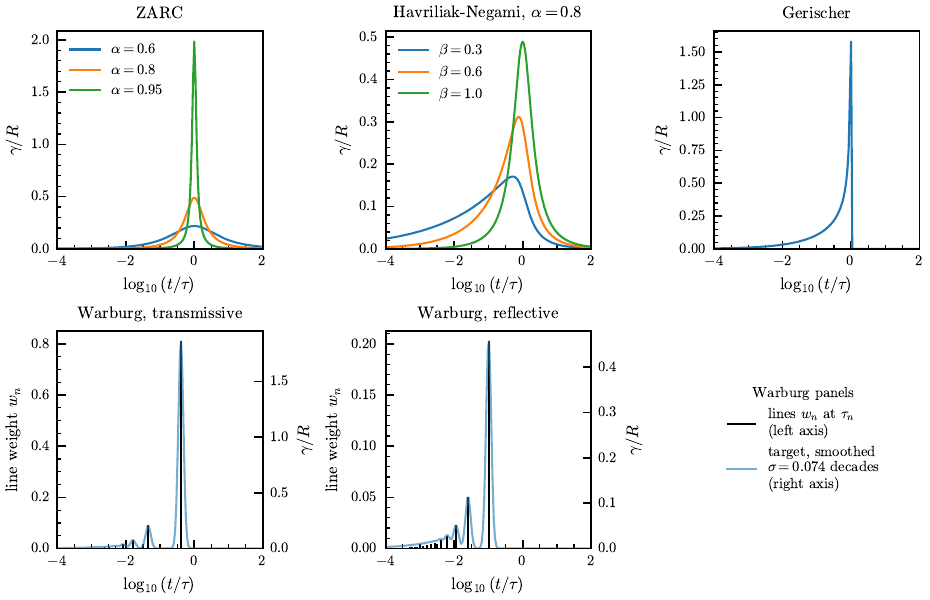}
    \caption{\gls{drt} targets of the five element types for $R = 1~\Omega$ and $\tau = 1$~s, on the grid used in training.
        Warburg panels: the lines $w_n$ at $\tau_n$ (left axis) and the target smoothed with $\sigma = 0.074$ decades (right axis).}
    \label{fig:element_drts}
\end{figure}

\paragraph{Analytical DRT Targets}
The \gls{drt} $\gamma$ of each element follows in closed form.
It is written as a function of the relaxation time $t$, with $y = t/\tau$ for an element with the time constant $\tau$.
For the ZARC, it follows from the Fuoss-Kirkwood relation~\cite{10.1016/j.elecom.2025.108100}:
\begin{equation}
    \gamma(u) = -\frac{1}{\pi} \text{Im}\left\{ Z\left(u + j\frac{\pi}{2}\right) + Z\left(u - j\frac{\pi}{2}\right)^* \right\},
    \label{eq:fuoss_kirkwood}
\end{equation}
where $u = \ln t$.
For a single ZARC, this yields:
\begin{equation}
    \gamma_{\mathrm{ZARC}}(t) = \frac{R}{\pi}\, \frac{y^{\alpha} \sin\alpha\pi}{y^{2\alpha} + 2y^{\alpha}\cos\alpha\pi + 1}.
    \label{eq:rq_drt}
\end{equation}
For the HN element~\cite{boukamp2018dfrt}:
\begin{equation}
    \gamma_{\mathrm{HN}}(t) = \frac{R}{\pi}\, \frac{y^{\alpha\beta} \sin\beta\theta}{\left(y^{2\alpha} + 2y^{\alpha}\cos\alpha\pi + 1\right)^{\beta/2}}, \quad
    \theta = \arg\!\left(y^{\alpha} + e^{j\alpha\pi}\right) \in [0, \pi].
    \label{eq:hn_drt}
\end{equation}
For the Gerischer element~\cite{boukamp2018dfrt}:
\begin{equation}
    \gamma_{\mathrm{G}}(t) = \frac{R}{\pi} \sqrt{\frac{y}{1 - y}} \;\; \text{for } y < 1, \qquad \gamma_{\mathrm{G}}(t) = 0 \;\; \text{for } y \geq 1.
    \label{eq:gerischer_drt}
\end{equation}
The finite Warburg elements expand into sums of relaxation terms, shown for the transmissive element in~\cite{boukamp2017flw, boukamp2018dfrt}:
\begin{equation}
    R\,z_{\mathrm{WT}}(j\omega\tau) = R \sum_{n=1}^{\infty} \frac{w_n^{T}}{1 + j\omega\tau_n^{T}}, \qquad
    R\,z_{\mathrm{WR}}(j\omega\tau) = \frac{R}{j\omega\tau} + R \sum_{n=1}^{\infty} \frac{w_n^{R}}{1 + j\omega\tau_n^{R}},
    \label{eq:warburg_expansion}
\end{equation}
with
\begin{equation}
    w_n^{T} = \frac{8}{(2n-1)^2\pi^2}, \quad \tau_n^{T} = \frac{\tau}{(n - \frac{1}{2})^2\pi^2}, \qquad
    w_n^{R} = \frac{2}{n^2\pi^2}, \quad \tau_n^{R} = \frac{\tau}{n^2\pi^2}.
    \label{eq:warburg_lines}
\end{equation}
For the reflective element, the expansion follows in the same way from the poles of $z_{\mathrm{WR}}$. They lie at $x = -n^2\pi^2$, $n \geq 1$, each with the residue 2, and at $x = 0$, with the residue 1.
Their \glspl{drt} are therefore sums of Dirac deltas:
\begin{equation}
    \gamma_{\mathrm{WT}}(t) = R \sum_{n=1}^{\infty} w_n^{T}\, \delta\!\left(\ln t - \ln\tau_n^{T}\right), \qquad
    \gamma_{\mathrm{WR}}(t) = R \sum_{n=1}^{\infty} w_n^{R}\, \delta\!\left(\ln t - \ln\tau_n^{R}\right).
    \label{eq:warburg_drt}
\end{equation}
The term $R/(j\omega\tau)$ of the reflective element is the capacitance $\tau/R$, which has no \gls{drt}.
Figure~\ref{fig:element_drts} shows the \gls{drt} of each element.
The total \gls{drt} is the sum over all elements.

\paragraph{Discretisation of the Targets}
The \gls{drt} targets are given on 343 logarithmically spaced points, $t = 10^{-8}$ to $10^{4}$~s, about 28.5 per decade.
The grid is wide enough that the tails of broad elements with time constants anywhere in the measured band stay on it.
Each target value is the mass of the \gls{drt} in its bin divided by the bin width, rather than the \gls{drt} at the bin centre.
A peak narrower than a bin could fall between two centres and be missed by sampling, but its mass is always counted.
For the ZARC and HN elements, the mass is integrated numerically with ten points per bin.
The Gerischer \gls{drt} is singular at $t = \tau$, so its mass per bin follows exactly from its cumulative distribution, $(2R/\pi)\arcsin\sqrt{\min(t, \tau)/\tau}$, at the bin edges.
Each Warburg line has all its mass at one point. It is split between the two nearest bin centres, linearly in $\ln t$, so that the nearer centre receives the larger share.
Only the first 400 lines are kept, as the rest carry less than 0.1\,\% of the mass.

The Gerischer cusp and the Warburg lines are much sharper than any ZARC peak.
Unsmoothed, they dominated the shape loss in training.
Their targets are therefore smoothed with a Gaussian in $\ln t$, with $\sigma = 0.074$ decades.
This gives a smoothed line the full width at half maximum of 0.175 decades, slightly more than the 0.143 decades of the sharpest ZARC ($\alpha = 0.95$).
So no smoothed target is sharper than the sharpest ZARC.
The smoothing keeps the mass, and the impedances are not changed.

The grid ends at $t = 10^{-8}$~s.
Part of the \gls{drt} lies at shorter time constants: the fast tails of the HN and ZARC elements, and the Warburg lines below the grid.
For these, $\omega t < 10^{-2}$ at all measured frequencies, so their terms $1/(1 + j\omega t)$ are close to one.
This part therefore acts as a resistance in series. Its mass is collected in the resistance $R_{fast}$.
The Warburg lines beyond the first 400 are added to $R_{fast}$ as well.
The capacitances, of the reflective Warburg elements and the series capacitor, have no \gls{drt}. They enter the clean spectrum through the term $q/(j\omega)$ of Eq.~\eqref{eq:refit}, with $q = \sum 1/C$ in normalised units.
To check the targets, each clean spectrum is rebuilt from the \gls{drt}, $R_{fast}$, $L$ and $q$.
For spectra with only ZARCs, the median relative error is $2 \cdot 10^{-5}$.
With the smoothed Gerischer and Warburg targets, it is at most $0.09\,\%$ (99th percentile $0.54\,\%$).
This is below the proportional noise level of $0.07$ to $1.2\,\%$, described below.

\paragraph{Frequency Grids and Parameters}
Each spectrum is computed on one of 50 fixed frequency grids with logarithmically spaced frequencies (Table~\ref{tab:generator}).
The 50 grids span $f_{min}$ from 1.0~mHz to 0.81~Hz and $f_{max}$ from 0.42 to 81~kHz, with 54 to 299 points, or 8 to 63 per decade.
The grids for model selection and testing are drawn in the same way but are not among these 50 (Table~\ref{tab:datasets}).

The total resistance $R_{tot}$ of a spectrum is divided among the $K$ elements in random shares:
\begin{equation}
    R_k = R_{tot} \frac{r_k}{\sum_{i=1}^{K} r_i}, \quad r_k \sim \mathcal{U}(0, 1).
    \label{eq:r_partition}
\end{equation}
The time constants are drawn log-uniformly from the measured band of the grid,
\begin{equation}
    \log_{10}\tau_k \sim \mathcal{U}\!\left(\log_{10}\frac{1}{2\pi f_{max}} - 0.5,\; \log_{10}\frac{1}{2\pi f_{min}} + 0.5\right),
    \label{eq:tau_sampling}
\end{equation}
so the processes may lie up to half a decade outside the measured band.
The range of $\tau_k$ is also kept at least two decades inside the \gls{drt} grid, from $10^{-6}$ to $10^{2}$~s, which keeps at least 97\,\% of the \gls{drt} of the broadest ZARC ($\alpha = 0.6$) on the grid.
The elements are sorted by $\tau_k$. The element type does not depend on $\tau_k$, except for the reflective Warburg element.
The series capacitor is set through its reactance at the lowest measured frequency, so that its low-frequency branch is comparable to the arcs in size.

\paragraph{Noise Corruption}
Each spectrum is corrupted with four kinds of noise:
\begin{equation}
    Z_{noisy}(f) = Z(f) + \left(\sigma_p(f) + \sigma_a\right)\epsilon(f) + o(f) + d(f),
    \label{eq:noise_model}
\end{equation}
where $\epsilon(f)$ is complex Gaussian noise with unit variance in the real and in the imaginary part.
The proportional noise has the standard deviation
\begin{equation}
    \sigma_p(f) = \sigma_0 \left(1 + k\, s(f)^2\right) |Z(f)|, \quad
    s(f) = \frac{\log f_{max} - \log f}{\log f_{max} - \log f_{min}}.
    \label{eq:proportional_noise}
\end{equation}
The position $s(f)$ is 0 at the highest and 1 at the lowest frequency, so the noise can be up to four times larger at low frequencies.
The absolute noise $\sigma_a$ is the same at all frequencies and is given relative to the polarisation resistance.
The two parts share one draw $\epsilon(f)$, so their standard deviations add. With independent draws, the total would be at most 29\,\% smaller, which is small compared with the drawn ranges of $\sigma_0$ and $\sigma_a$.
The outliers $o(f)$ move single points in a random direction, by a multiple of the local standard deviation.
The low-frequency drift is
\begin{equation}
    d(f) = 0.005\, \xi\, s(f)^2\, Z(f), \quad \xi \sim \mathcal{N}(1, 0.5^2).
    \label{eq:drift_noise}
\end{equation}
The ranges and the share of spectra of each kind are given in Table~\ref{tab:generator}.
The noise is drawn anew each time a spectrum enters a training batch, so the model never sees the same noisy spectrum twice.

\paragraph{Data Sets}
Table~\ref{tab:datasets} lists the synthetic data sets.
The training set combines two groups of spectra on the 50 training grids, both with 1 to 9 elements.
The first group follows the generator of Table~\ref{tab:generator}.
The second contains only ZARC elements and raises the share of ZARC-only spectra to about 65\,\%, because the error of the predicted \gls{drt} grows with the number of ZARCs (Section~\ref{sec:results_synthetic}).
The share was not tuned.
Spectra with an estimated polarisation resistance below 1~m$\Omega$, or with a \gls{drt} area above 2, are removed.
An area above 2 means that the estimated polarisation resistance is less than half of the \gls{drt} mass, which happens when a large part of the \gls{drt} lies outside the measured band.
This removes 7.5\,\% of the spectra and leaves about 16.9 million for training and 0.21 million for validation.
The model receives the noisy spectrum, normalised as in Section~\ref{sec:preprocessing}, with $R_s$ and $R_{pol}$ estimated from the noisy spectrum itself, as for a measured one.
The targets are the shape of the clean \gls{drt} and the clean spectrum, normalised with the same $R_s$ and $R_{pol}$ (Section~\ref{sec:loss}).

The held-out, selection and test sets each use five grids that are not among the 50 training grids: three wide grids, one narrow grid, and one wide grid with a fixed density of 5 (held-out) or 10 (selection and test) points per decade.
The selection and test sets come in two forms.
The mixed form uses the generator of Table~\ref{tab:generator}.
The ZARC form contains only ZARC elements, with the noise of an earlier generator: 0.5\,\% proportional noise and the drift of Eq.~\eqref{eq:drift_noise} in every spectrum.
The selection sets were used to compare training variants.
The test sets were generated later, with a new seed and new grids, and were not used for training or for any choice of the model.
In the sensitivity study, they are reported next to the selection sets.

\begin{table}[t]
    \centering
    \footnotesize
    \caption{Synthetic data sets. All sets have 1 to 9 elements, except the two-ZARC test.}
    \label{tab:datasets}
    \begin{tabular}{>{\raggedright\arraybackslash}p{2.6cm}>{\raggedright\arraybackslash}p{3.0cm}>{\raggedright\arraybackslash}p{4.4cm}>{\raggedright\arraybackslash}p{4.4cm}}
        \toprule
        \textbf{Set} & \textbf{Grids} & \textbf{Spectra} & \textbf{Use} \\
        \midrule
        Training, group 1 & 50 training grids & 20,000 per $K$ and grid, mixed & training \\
        Training, group 2 & 50 training grids & 20,500 per $K$ and grid, ZARC only & training \\
        Validation & 50 training grids & 500 per $K$ and grid, mixed & choice of the checkpoint \\
        Held-out & 5 further grids & 84,615 in total, mixed & examples (Section~\ref{sec:results_synthetic}), gain check \\
        Selection & 5 further grids & 2,000 per $K$ and grid, mixed and ZARC form & comparison of training variants \\
        Test & 5 further grids, generated later & 2,000 per $K$ and grid, mixed and ZARC form & reported results only \\
        Two-ZARC test & 1 grid, $10^{-3}$ to $10^{4}$~Hz & 50 noise draws per case & resolution of two peaks \\
        \bottomrule
    \end{tabular}
\end{table}

The two-ZARC test uses a circuit based on an earlier study~\cite{liu2020deep}: two ZARCs in series with $R_s = 10~\Omega$.
The fast ZARC has $R_1 = 50~\Omega$, and the slow one has $R_2 = R_1$.
Both have the same $\alpha$, with the values 0.7, 0.8, 0.9 and 0.95.
One further case has a smaller slow process, $R_2 = 0.1\,R_1$, at $\alpha = 0.9$.
The two time constants lie symmetrically around a centre $\tau_c$ of $10^{-3}$, $0.1$ or $10$~s, with a gap $\log_{10}(\tau_2/\tau_1)$ from 0.1 to 2 decades.
Each spectrum has 175 frequencies from $10^{-3}$ to $10^{4}$~Hz, 25 per decade.
The lowest frequency, 1~mHz, is the lowest frequency of the training grids.
Each case is repeated with 50 draws of absolute noise, at $\sigma = 0.1$, $0.5$ and $1~\Omega$.

\subsection{Training}
\label{sec:training}

\paragraph{Batches}
Each batch holds 128 spectra on one frequency grid, so all spectra share the same frequencies and form full matrices without padding.
The kernel of the \gls{eis} loss (Eq.~\eqref{eq:eis_loss}) is then the same for the whole batch and is computed once.
The batches are shuffled within and across grids anew in every epoch.

\paragraph{Optimisation}
The network is trained with AdamW~\cite{loshchilov2019adamw}, with weight decay $10^{-5}$, for 4 epochs, or 526,596 steps.
The learning rate follows a one-cycle schedule~\cite{smith2019superconvergence}: it rises from $10^{-5}$ to $2.5 \times 10^{-4}$ over the first 30\,\% of the steps and then falls along a cosine to $10^{-10}$.
The gradient norm is clipped at 0.3, and the forward pass runs in bfloat16 precision.
An exponential moving average of the weights with decay 0.999~\cite{polyak1992acceleration, kingma2015adam}, an average over about the last 1000 steps, is kept during training.

\paragraph{Choice of the Checkpoint}
Every 1000 steps, the averaged weights are evaluated on 100 fixed validation batches (12,800 spectra), by the mean squared error of the \gls{drt}.
The averaged weights with the lowest validation error, at step 481,000, are the used model.

\paragraph{Seeds}
The network was trained with six seeds and otherwise identical settings.
The used model is the run with seed 2. It was chosen from the first two runs, as seed 1 failed to separate two ZARCs with slow time constants. The other four seeds were trained afterwards to measure the spread (Section~\ref{sec:results_synthetic}).
The measured data were not used for this choice.

\subsection{Experimental Datasets}
\label{sec:experimental_datasets}

To evaluate the generalisation capability of the proposed framework, the pretrained architecture was applied, without any dataset-specific fine-tuning, to five independent experimental datasets covering different operating regimes, degradation mechanisms, and experimental objectives.

\paragraph{Solid-oxide fuel cell stack monitoring campaign}
The first dataset consists of 603 \gls{eis} measurements acquired during a 3600-hour operation of a six-cell \gls{sofc} stack, including several fuel starvation events, emergency shutdowns due to H$_2$ shortage, and an unplanned power loss~\cite{nusev2021condition, boskoski2024vb, gradisar2026uot}.
This dataset is used to evaluate the zero-shot reconstruction and the latent distance at the annotated operational events (Section~\ref{sec:results_experimental}).

\paragraph{Operating condition study}
The second dataset corresponds to the experimental study presented in~\cite{boskoski2024phm}, where an industrial-scale solid-oxide electrolyser cell (\gls{soec}, $100$~cm\textsuperscript{2}) was operated under three representative conditions: high hydrogen content at moderate current density (Condition~1, $700$~mA~cm\textsuperscript{-2}, $20\%$~H$_2$, $60$~h), low hydrogen content at the same current density (Condition~2, $700$~mA~cm\textsuperscript{-2}, $10\%$~H$_2$, $85$~h), and elevated current density with unstable steam supply (Condition~3, $900$~mA~cm\textsuperscript{-2}, $120$~h).
The dataset has 71 spectra: 16, 23 and 32 in Conditions 1 to 3.
Changes were originally characterised using frequency-resolved Kullback-Leibler divergence analysis. The dataset is used to examine whether the change of the predicted \gls{drt} shows the same transitions.

\paragraph{Multi-regime degradation campaign}
The third dataset consists of 1248 \gls{eis} spectra collected during a 2650-hour experimental campaign on a commercial $4\times4$~cm\textsuperscript{2} electrolyte-supported cell~\cite{mutter2026benchmark}.
The campaign comprised six sequential operating phases: steam electrolysis at $300$~mA~cm\textsuperscript{-2} (P1, $1000$~h), co-electrolysis at $300$~mA~cm\textsuperscript{-2} (P2, $400$~h) and $500$~mA~cm\textsuperscript{-2} (P3, $200$~h), a return to steam electrolysis (P4, $300$~h), reversible EC/FC operation at $300/{-150}$~mA~cm\textsuperscript{-2} (P5, $264$~h), and a final steam electrolysis phase (P6, $300$~h).
This dataset is used to evaluate the zero-shot reconstruction and whether the latent distance changes at the transitions between operating phases.

\paragraph{PEM fuel cell humidity study}
The fourth dataset comes from a commercial \gls{pem} fuel cell system with 80 cells of 200~cm\textsuperscript{2} and 8.5~kW~\cite{stepancic2019fault}.
The impedance of single cells was measured with a pseudo-random binary sequence at a stack current of 80~A.
During the experiment, the humidity of the inlet air was changed to cause drying and flooding of the cells.
The dataset has 28 spectra in seven blocks of four, measured about one minute apart.
The relative humidity of the inlet air was about 9.5\,\% in blocks 1 and 2, 6 to 7\,\% in blocks 3 and 4, 73 to 81\,\% in blocks 5 and 6, and 11.6\,\% in block 7.
Each spectrum has 64 frequencies from 2 to 500~Hz.
Points below 2~Hz are left out, because repeated measurements there differ by more than 5\,\%.
This dataset is used to evaluate the zero-shot reconstruction (Section~\ref{sec:results_experimental}).

\paragraph{Battery pack}
The fifth dataset comes from a pack of 100 cylindrical 18650 cells with a nominal capacity of 3000~mAh, arranged in 10 banks of 10 cells.
The campaign is ongoing and has not been published.
The cells are high-energy commercial LG cells with a Ni-rich nickel-manganese-cobalt cathode (LiNi$_{0.84}$Mn$_{0.06}$Co$_{0.10}$O$_2$) and a graphite anode with 2~wt.\,\% of SiO$_x$.
The cathode and anode composites are about 50 and 54~$\mu$m thick.
The electrolyte is LiPF$_6$ in dimethyl carbonate, ethylene carbonate and propylene carbonate, with succinonitrile as an additive, in an estimated molar ratio of 50:42:7:1.
The composition was determined on pristine cells by SEM-EDX, ICP-MS, X-ray micro-computed tomography, FIB-SEM and NMR.
The impedance of one bank at a time is measured on 128 frequencies from 1.4~mHz to 1~kHz.
The dataset has 100 spectra, one complete cycle over the 10 banks, measured from 4 to 7 October 2026.
The campaign started in February 2025.
Spectra of bank 1 from three other dates, 3 July 2025, 16 March 2026 and 7 October 2026, were used during the development of the model.
They motivated the reflective Warburg element and the series capacitor of the synthetic corpus (Section~\ref{sec:synthetic}) and were part of the measured data used to choose between model variants.
The last of them was measured 9 hours after the end of the cycle used here, the other two 7 and 15 months before it.
The 100 spectra used here were not used during development.
This dataset is used to evaluate the zero-shot reconstruction (Section~\ref{sec:results_experimental}). 
\section{Results}
\label{sec:results}

The proposed framework is evaluated along two axes: reconstruction fidelity on held-out synthetic data spanning the circuit complexities used in training (Section~\ref{sec:results_synthetic}), and zero-shot generalisation to five independent experimental datasets (Section~\ref{sec:results_experimental}). The central practical question is whether one pretrained model can produce useful DRT reconstructions across experimental systems without dataset-specific fine-tuning, and whether its latent distance changes at known events. Its reconstruction errors are compared with those of the earlier \gls{cnn} framework~\cite{gorenc2026cnn}, which is fitted separately to each dataset. The comparison also checks whether the two models identify the same operational changes.

\subsection{Reconstruction Fidelity on Synthetic Held-Out Data}
\label{sec:results_synthetic}

\begin{figure}[H]
    \centering
    \includegraphics{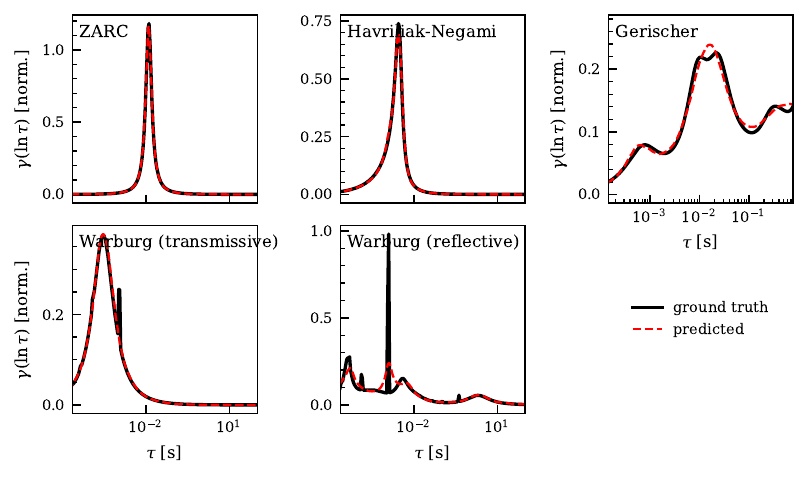}
    \caption{Best \gls{drt} reconstruction per element type on held-out synthetic test data, selected by impedance-space residual. Black: ground truth. Red (dashed): model prediction.}
    \label{fig:drt_best_per_pole}
\end{figure}

\begin{figure}[H]
    \centering
    \includegraphics{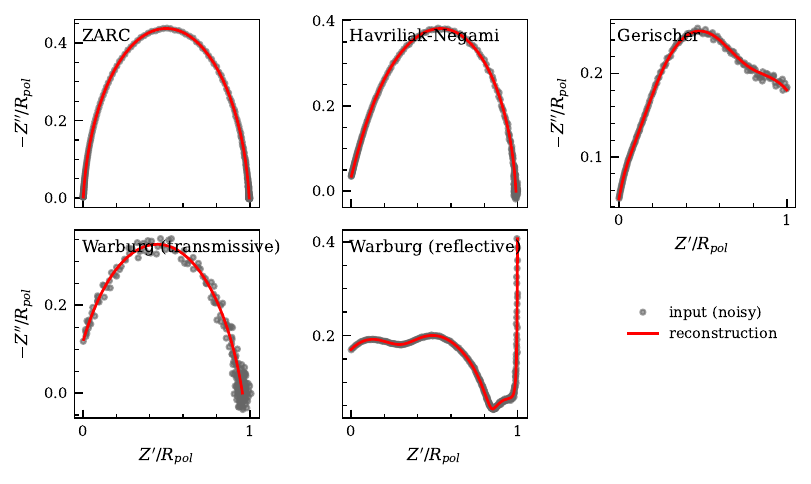}
    \caption{Corresponding impedance-domain reconstruction for the samples in \figurename~\ref{fig:drt_best_per_pole}. Grey markers: noisy input. Red: reconstruction from the predicted \gls{drt}.}
    \label{fig:nyquist_best_per_pole}
\end{figure}

\figurename~\ref{fig:drt_best_per_pole} shows, for each element type, the held-out sample with the lowest impedance-space residual among spectra whose arcs are visible in the Nyquist plot: no series capacitor, an inductive reactance at the highest frequency below 1\,\% of $R_{pol}$, a capacitive reactance at the lowest frequency of at most $R_{pol}$, and at least half of the \gls{drt} area inside the measured window.
A spectrum with a reflective Warburg element is not used for the transmissive panel, so the two Warburg panels show different spectra.
These examples are the best case for each element type. They contain one to eight elements and show isolated and overlapping peaks.
How close two peaks may lie in general is quantified by the two-ZARC test below.
For the same samples, \figurename~\ref{fig:nyquist_best_per_pole} compares the noisy input impedance with the impedance reconstructed from the predicted \gls{drt} through Eq.~\eqref{eq:refit}. The close agreement shows that, in these examples, the recovered peak distributions also reproduce the input impedance under the physics-informed reconstruction objective (Section~\ref{sec:loss}). This provides a synthetic-data check of both peak resolution and impedance-domain consistency. It does not by itself quantify average performance over the full test split.

\begin{figure}[H]
    \centering
    \includegraphics{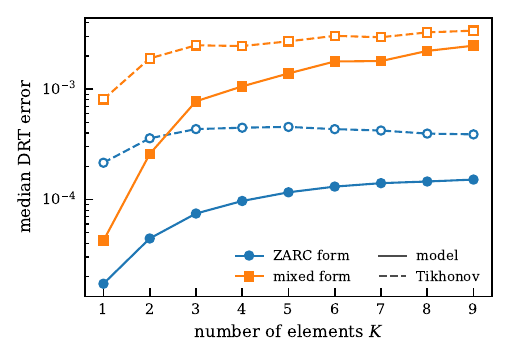}
    \caption{Median \gls{drt} error of the used model (solid) and of the Tikhonov \gls{drt} (dashed) on the synthetic test sets against the number of elements $K$. The Tikhonov regularisation weight and range of $\tau$ were chosen against the true \gls{drt} on the selection sets.}
    \label{fig:error_by_count}
\end{figure}

\paragraph{Error by Element Count}
The median \gls{drt} error grows with the number of elements: from one to nine elements by a factor of about 9 in the ZARC form and about 60 in the mixed form (\figurename~\ref{fig:error_by_count}).
As a classical reference, the same spectra were inverted by non-negative Tikhonov regularisation with a second-difference penalty and weights $1/|Z|$.
Its regularisation weight and its range of $\tau$, the window $1/(2\pi f)$ of the measured frequencies widened by up to two decades, were chosen to minimise the \gls{drt} error against the true \gls{drt} on 500 selection spectra of each form.
This is the best fixed setting of the classical method, and it is not available for measured data.
The proposed model has the lower error at every element count. The Tikhonov error is 12.5 times larger for one element and 2.6 times for nine in the ZARC form, and 19 and 1.4 times in the mixed form.

\begin{figure}[H]
    \centering
    \includegraphics[width=\textwidth]{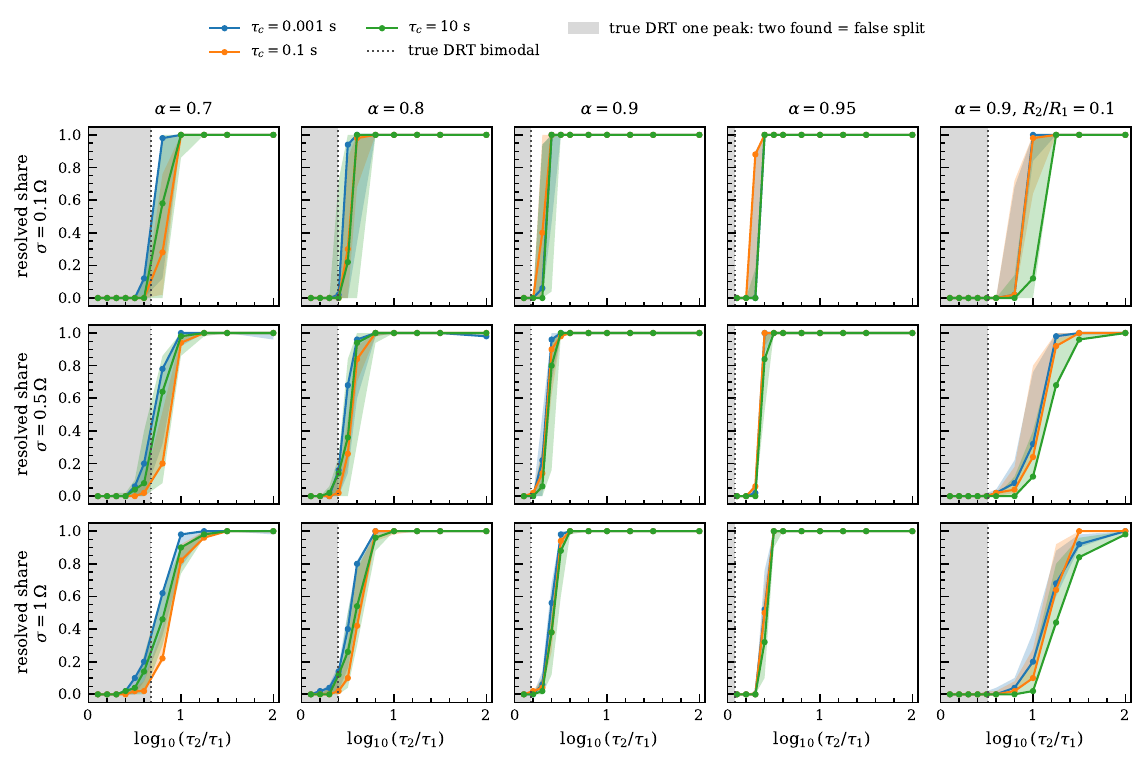}
    \caption{Share of resolved draws in the two-ZARC test against the gap $\log_{10}(\tau_2/\tau_1)$. Rows: noise level $\sigma$. Columns: $\alpha$ of both ZARCs. Last column: $\alpha = 0.9$ with $R_2/R_1 = 0.1$. Colours: centre $\tau_c$ of the pair. Lines: the used model. Bands: range over the six seeds. Dotted line and grey region: gaps at which the true \gls{drt} has only one maximum.}
    \label{fig:two_zarc_resolution}
\end{figure}

\paragraph{Resolution of Two Peaks}
The two-ZARC test (Section~\ref{sec:synthetic}) measures how close two processes can lie before the estimate merges them.
A draw counts as resolved when the two largest maxima of the estimated \gls{drt} each lie closer to their own true peak than to the other one, that is, within half the gap.
Maxima are the bins of the estimate at least as high as both neighbours, with no threshold, inside the window $1/(2\pi f)$ of the measured frequencies. The gap is that of the two ZARCs of the circuit, also where their sum has only one maximum.
\figurename~\ref{fig:two_zarc_resolution} shows the share of resolved draws for the used model, and the range over all six seeds.
In the grey region, the true \gls{drt} itself has only one maximum, so two maxima found there are a false split.

For two ZARCs with equal $R$ and $\alpha$, the gap needed depends mainly on $\alpha$.
The centre $\tau_c$ of the pair changes the gap needed for 90\,\% resolved draws by at most 0.25 decades, with no consistent order, so the resolution hardly depends on where the pair lies in the measured band.
At $\alpha = 0.9$ and $0.95$, at least 90\,\% of the draws are resolved from a gap of 0.4 decades at $\sigma = 0.1~\Omega$, and from 0.5 decades at $\sigma = 1~\Omega$.
The true \gls{drt} has two maxima already from 0.18 and 0.09 decades, so for sharp peaks the limit lies in the model and not in the data.
At $\alpha = 0.8$ and $0.7$, the peaks are broader, and the true \gls{drt} has two maxima only from 0.40 and 0.68 decades.
The model resolves them from 0.5 to 0.8 and from 0.8 to 1.25 decades, depending on the noise.
The position of the pair in the frequency range changes these values by at most one step of the gap grid.
On a grid that extends to 0.1~mHz, below all training grids, the slowest position needs up to 0.3 decades more, and one seed finds false splits in 21\,\% of these draws.

When the slow process is ten times smaller ($R_2/R_1 = 0.1$, $\alpha = 0.9$), the true \gls{drt} has two maxima from 0.52 decades.
The model resolves 90\,\% of the draws from 1.0 to 1.5 decades, and from 2 decades at the slowest position with the highest noise.
A small process next to a dominant one is therefore the hardest case.

The Tikhonov \gls{drt} of the same draws, with the setting chosen for the ZARC form, needs larger gaps for equal ZARCs.
At $\alpha = 0.9$ and $0.95$, it resolves 90\,\% of the draws from 0.8 decades, against 0.4 to 0.6 decades for the model.
At $\alpha = 0.8$, it needs 0.8 to 1.0 decades, against 0.5 to 0.8.
At $\alpha = 0.7$, both need about one decade, from 0.8 to 1.25 for the model and from 1.0 to 1.25 for the Tikhonov \gls{drt}.
For a small process next to a dominant one, the Tikhonov \gls{drt} is better. It resolves 90\,\% of the draws from 0.8 to 1.0 decades, where the model needs 1.0 to 2.0.

False splits are rare.
Below the gap at which the true \gls{drt} becomes bimodal, the used model finds two maxima in 0.9\,\% of the draws, and the six seeds in 0.2 to 1.4\,\%.
The Tikhonov \gls{drt} finds them in 2.0\,\%.
\ref{app:element_count} reads the number of elements of spectra with up to nine elements from the estimated \gls{drt}, and shows where the noise of the spectrum limits it.

\paragraph{Spread over Seeds}
Table~\ref{tab:seed_spread} gives the results of the six seeds on the test sets, each relative to the mean of the six.
The \gls{drt} error varies by at most 10\,\% between seeds, and the roughness by at most 4\,\%.
The residual and the area error vary more, by up to 18\,\%.
The used seed lies within the spread of the other seeds, except for the residual in the ZARC form, where it has the highest value of the six.

\begin{table}[H]
    \centering
    \caption{Median results of the six seeds on the synthetic test sets, each relative to the mean of the six seeds. The last column gives the mean. Bold: the best seed for each output, for the roughness the one closest to 1. Shaded: the used seed. False splits: share of two-ZARC draws with two maxima where the true \gls{drt} has one.}
    \label{tab:seed_spread}
    \begin{tabular}{lc>{\columncolor{gray!15}}cccccc}
        \toprule
        Output & 1 & 2 & 3 & 4 & 5 & 6 & Mean \\
        \midrule
DRT error (mixed) & \textbf{0.98} & 1.00 & 1.01 & 1.02 & 0.99 & 1.01 & $1.01 \times 10^{-3}$ \\
DRT error (ZARC) & \textbf{0.91} & 0.96 & 0.97 & 1.10 & 1.07 & 0.99 & $1.04 \times 10^{-4}$ \\
residual (mixed) & 0.92 & 1.06 & 1.00 & 0.95 & \textbf{0.91} & 1.17 & $2.26 \times 10^{-2}$ \\
residual (ZARC) & 0.99 & 1.15 & 1.06 & 0.90 & \textbf{0.87} & 1.03 & $1.62 \times 10^{-2}$ \\
area error (mixed) & \textbf{0.87} & 0.99 & 0.94 & 1.01 & 1.03 & 1.16 & $3.01 \times 10^{-2}$ \\
area error (ZARC) & \textbf{0.82} & 0.92 & 0.91 & 1.02 & 1.17 & 1.16 & $2.68 \times 10^{-2}$ \\
roughness (mixed) & 1.01 & 0.99 & \textbf{1.03} & 1.01 & 0.99 & 0.96 & $1.66 \times 10^{-1}$ \\
roughness (ZARC) & 1.01 & 0.98 & 1.03 & 1.03 & 0.99 & \textbf{0.96} & $1.21$ \\
false splits (two-ZARC) & 2.27 & 1.45 & 0.62 & 0.68 & 0.65 & \textbf{0.33} & $5.93 \times 10^{-3}$ \\
\bottomrule
     \end{tabular}
\end{table}

\subsection{Zero-Shot Generalisation to Experimental Data}
\label{sec:results_experimental}

The framework is evaluated on five independent experimental datasets (Section~\ref{sec:experimental_datasets}) spanning distinct electrochemical technologies and measurement protocols. The transformer is evaluated zero-shot: a single pretrained model is applied without access to these datasets during training or dataset-specific fine-tuning. The \gls{cnn} baseline~\cite{gorenc2026cnn}, by contrast, uses a dedicated 12,000-parameter network fitted to each dataset's measured impedance. This comparison therefore tests different capabilities: the CNN's dataset-specific reconstruction accuracy and the transformer's ability to transfer across datasets while its latent distance still changes at the annotated events.

\begin{figure}[H]
    \centering
    \includegraphics{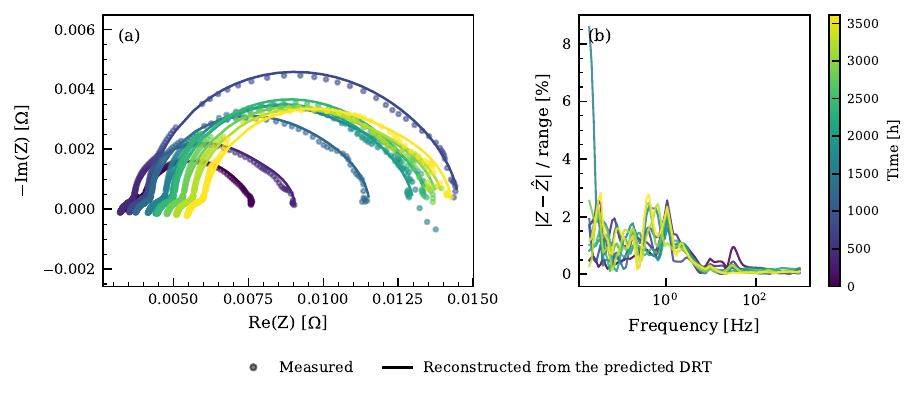}
    \caption{Zero-shot reconstruction on the \gls{sofc} stack monitoring dataset~\cite{nusev2021condition}. \textbf{(a)}~Measured (markers) and reconstructed (lines) Nyquist plot of ten spectra evenly spaced over the campaign, coloured by time. \textbf{(b)}~Range-normalised residual $|Z - \hat{Z}|$ vs. frequency.}
    \label{fig:eis_Zs}
\end{figure}

\begin{figure}[H]
    \centering
    \includegraphics{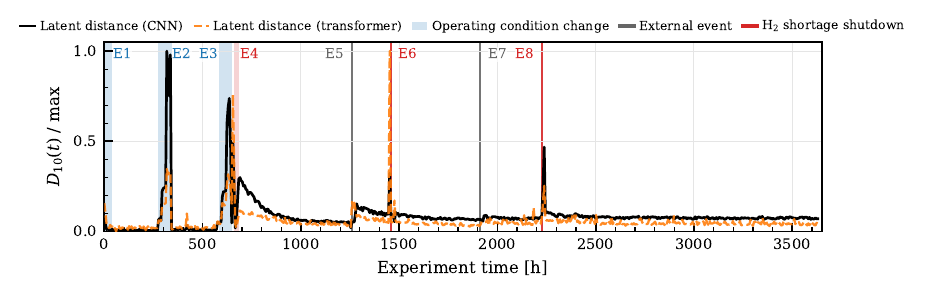}
    \caption{Normalised latent distance $D_{10}(t)/\max$ over time for the \gls{cnn} baseline~\cite{gorenc2026cnn} and the proposed transformer on the \gls{sofc} stack monitoring dataset. Annotated events, as identified in~\cite{gorenc2026cnn}: E1 start-up, E2 increased fuel utilisation, E3 increased current, E4, E6 and E8 H$_2$-shortage shutdowns, E5 power outage, E7 facility relocation.}
    \label{fig:comparison_dataset1}
\end{figure}

\paragraph{Solid-oxide fuel cell stack monitoring campaign}
\figurename~\ref{fig:eis_Zs} shows reconstruction quality across a representative series of spectra from this campaign.
The latent distance is compared with that of the \gls{cnn} baseline, which used the same $D_{10}(t)$ latent-distance metric~\eqref{eq:health_distance} to identify eight operational events over the campaign, also recovered by unbalanced optimal transport comparison of reconstructed \glspl{drt}~\cite{gradisar2026uot} (E1--E8: start-up, fuel utilisation and current changes, three H$_2$-shortage shutdowns, a power outage, and a facility relocation).
\figurename~\ref{fig:comparison_dataset1} shows the normalised latent distance $D_{10}(t)/\max$ for both models over the full 3600~h, with these events annotated.
The latent distance of the transformer rises at all eight annotated events, at E7 only slightly.
The transformer never saw this stack during training, yet its latent distance marks the same event times as the \gls{cnn} fitted to it.
Distances between the predicted \glspl{drt}, such as unbalanced optimal transport~\cite{gradisar2026uot}, can be applied to the same output.

\begin{figure}[H]
    \centering
    \includegraphics{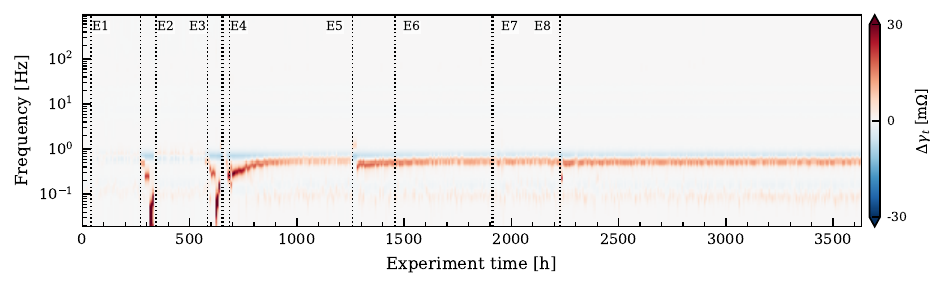}
    \caption{Change of the predicted \gls{drt} on the \gls{sofc} stack monitoring dataset, $\Delta\gamma_t$~\eqref{eq:drt_change}, against the spectrum at 60~h, the reference of $D_{10}$, on the characteristic frequency $f = 1/(2\pi\tau)$ within the measured frequencies. Dotted lines mark the events E1--E8 of \figurename~\ref{fig:comparison_dataset1}. The colour scale is set by the spectra outside the operating changes E1--E3. Inside them, $\Delta\gamma_t$ exceeds it. Spectrum 239 is left out.}
    \label{fig:drt_evolution_sofc}
\end{figure}

The predicted \gls{drt} shows what changes at these events.
Its change is referred to a reference spectrum,
\begin{equation}
    \Delta\gamma_t(\ln\tau) = \gamma_t(\ln\tau) - \gamma_{ref}(\ln\tau),
    \label{eq:drt_change}
\end{equation}
and is shown against the characteristic frequency, within the measured frequencies.
\figurename~\ref{fig:drt_evolution_sofc} shows $\Delta\gamma_t$ against the reference spectrum of $D_{10}$.
Before E4, the main \gls{drt} peak lies at about 0.7~Hz and $R_{pol}$ is about 5.8~m$\Omega$.
During the operating changes E2 and E3, $R_{pol}$ rises up to about 75~m$\Omega$ and the \gls{drt} grows below 0.3~Hz.
Both return to their earlier values after each change.
After the H$_2$-shortage shutdown E4, the main peak moves to about 0.3~Hz and $R_{pol}$ rises to about 18~m$\Omega$.
Over the next 300~h, the peak returns to about 0.5~Hz and $R_{pol}$ to about 10~m$\Omega$.
Neither returns to its value before E4.

\begin{figure}[H]
    \centering
    \includegraphics{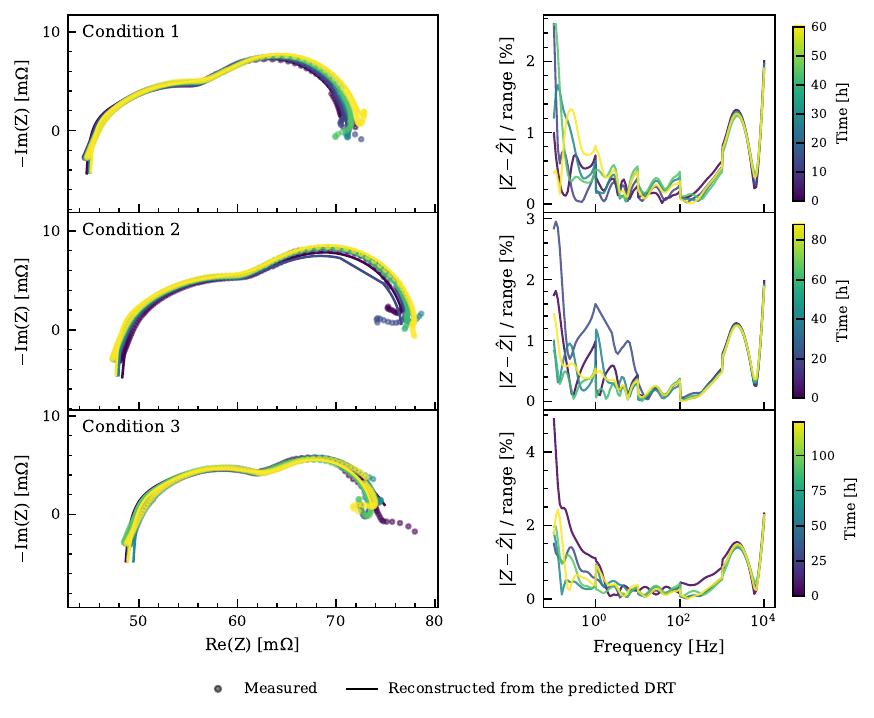}
    \caption{Zero-shot reconstruction across three \gls{soec} operating conditions~\cite{boskoski2024phm}. Each row shows five spectra evenly spaced over one condition, coloured by time. \textbf{Left}:~measured (markers) and reconstructed (lines) Nyquist plot. \textbf{Right}:~range-normalised residual $|Z - \hat{Z}|$ vs. frequency.}
    \label{fig:eis_all_conditions}
\end{figure}

\begin{figure}[H]
    \centering
    \includegraphics{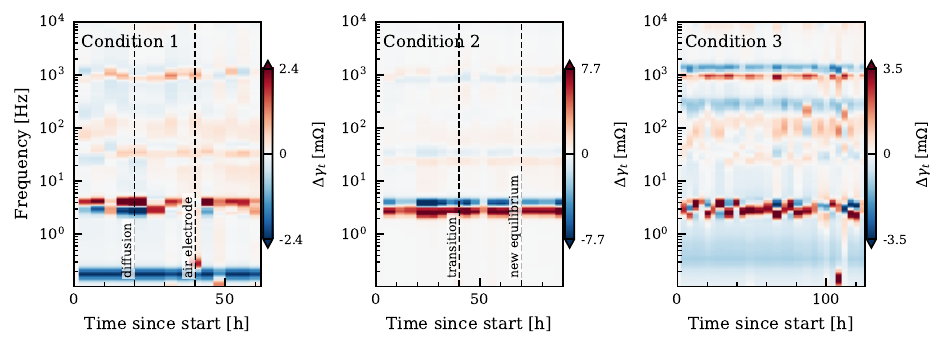}
    \caption{Change of the predicted \gls{drt}, $\Delta\gamma_t$~\eqref{eq:drt_change}, in the three operating conditions~\cite{boskoski2024phm}, against the first spectrum of each condition, on the characteristic frequency $f = 1/(2\pi\tau)$ within the measured frequencies. Each condition has its own colour scale, clipped at the 99th percentile of $|\Delta\gamma_t|$, with arrows for larger values. Dashed lines mark the transitions identified in the original study.}
    \label{fig:drt_evolution_conditions}
\end{figure}

\paragraph{Operating condition study}
\figurename~\ref{fig:eis_all_conditions} shows reconstruction quality for representative spectra from each condition.
The original study identified, via frequency-resolved Kullback-Leibler divergence~\cite{boskoski2024phm}, a diffusion-related onset at $\sim$20~h and air-electrode changes at $\sim$40~h for Condition~1, two transitions toward a new equilibrium at $\sim$40~h and $\sim$70~h for Condition~2, and sustained activity throughout Condition~3, consistent with its persistent pulsating instability.
\figurename~\ref{fig:drt_evolution_conditions} shows the change of the predicted \gls{drt}~\eqref{eq:drt_change} in each condition, against its first spectrum.
In Condition~1, the \gls{drt} changes most between 1 and 10~Hz at 16 and 20~h, at the diffusion onset, and again at 44~h, after the air-electrode transition.
In Condition~2, the change between 1 and 10~Hz is largest at 24 and 28~h.
The \gls{drt} does not show separate changes at the transitions at 40 and 70~h.
In Condition~3, the \gls{drt} changes in every band throughout, in line with the pulsating instability.
In Conditions~1 and~3, the first spectrum differs from all later ones between 0.1 and 1~Hz, which gives the constant band in that range.

\begin{figure}[H]
    \centering
    \includegraphics{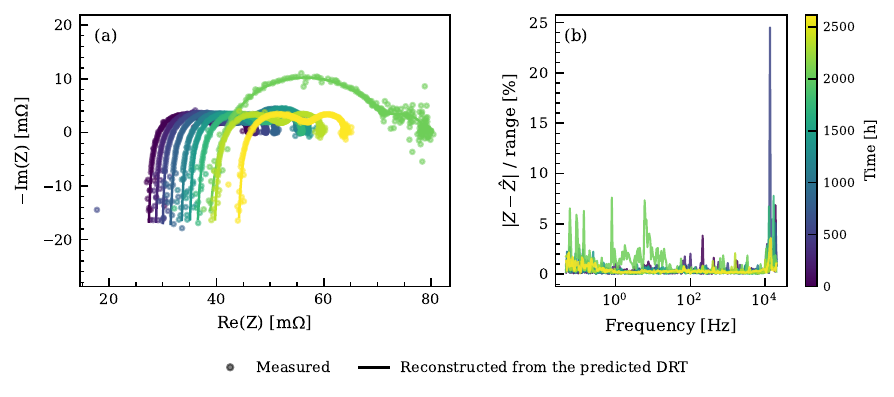}
    \caption{Zero-shot reconstruction on the long-term \gls{soec} degradation benchmark~\cite{mutter2026benchmark}. \textbf{(a)}~Nyquist plot of ten spectra evenly spaced over the campaign. \textbf{(b)}~Range-normalised residual vs. frequency, coloured by time.}
    \label{fig:eis_thd}
\end{figure}

\begin{figure}[H]
    \centering
    \includegraphics{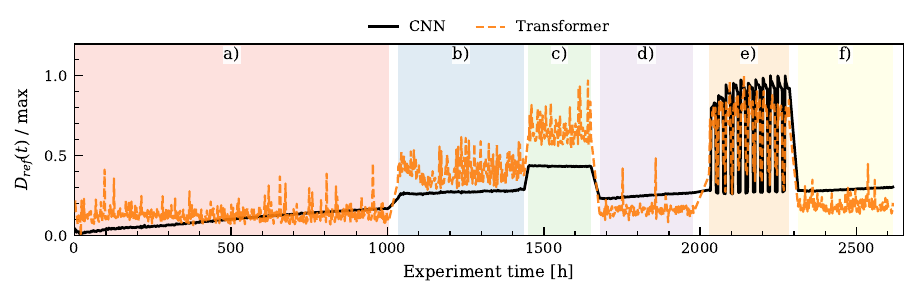}
    \caption{Normalised latent distance $D_{ref}(t)/\max$ over time for the \gls{cnn} baseline~\cite{gorenc2026cnn} and the proposed transformer, over the 2650~h degradation benchmark~\cite{mutter2026benchmark}.}
    \label{fig:comparison_dataset3}
\end{figure}

\paragraph{Multi-regime degradation campaign}
\figurename~\ref{fig:eis_thd} shows reconstruction quality across a representative subset of the time series, and \figurename~\ref{fig:comparison_dataset3} shows the corresponding $D_{10}(t)$ comparison over the full campaign.
In the \gls{cnn} baseline, this metric traced every regime transition identified through phase-by-phase \gls{drt} analysis~\cite{mutter2026benchmark}: the slope steepened at the onset of co-electrolysis (P2--P3), relaxed upon the return to steam electrolysis (P4), oscillated through the alternating EC/FC phase (P5), and settled into a slow drift during the final steam-electrolysis phase (P6, dominated by slow ohmic ageing).
The transformer's $D_{10}(t)$ changes at the phase changes, oscillates during P5 and drifts slowly during P6. It does not show the early drift in P1 and P2 seen in the \gls{cnn} baseline. This drift is dominated by the ohmic resistance $R_s$, which the normalisation removes before the encoder. $R_s$ is estimated by the normalisation and can be reported next to the latent distance. The latent distance therefore shows the regime changes of the campaign, but not the full phase-by-phase signature reported in Figure~12 of~\cite{gorenc2026cnn}.

\begin{figure}[H]
    \centering
    \includegraphics{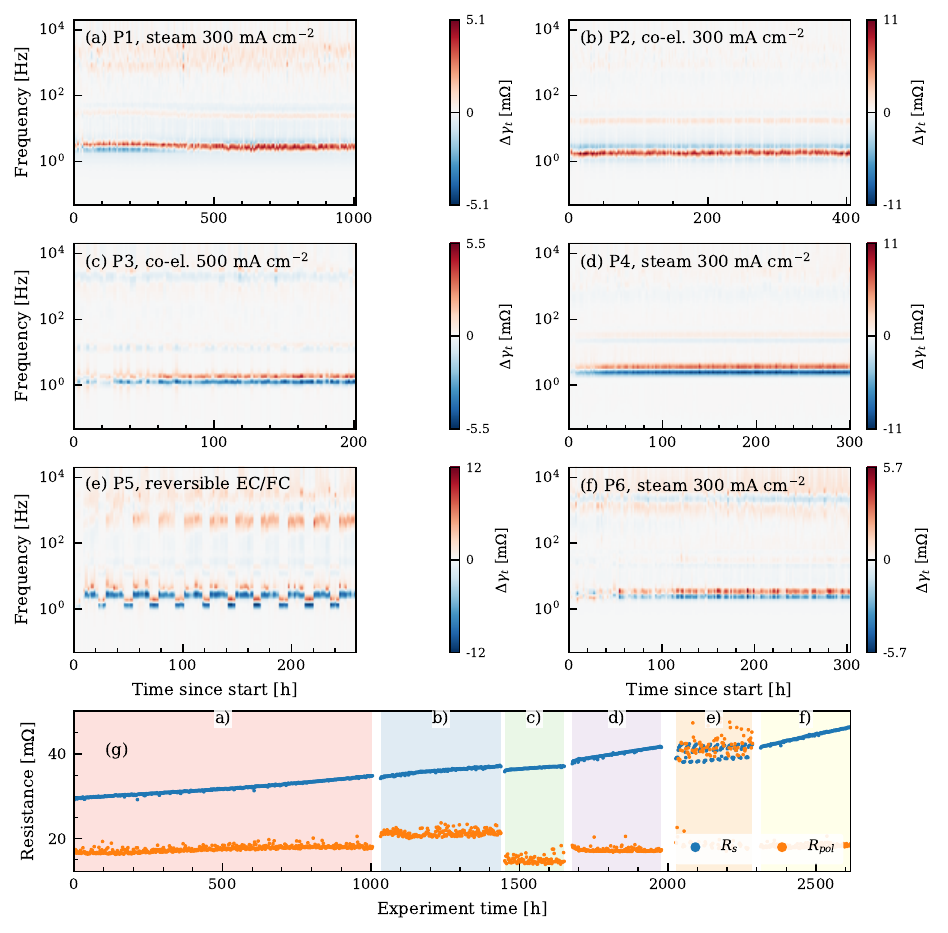}
    \caption{Change of the predicted \gls{drt} over the degradation benchmark~\cite{mutter2026benchmark}. \textbf{(a)--(f)}~$\Delta\gamma_t$~\eqref{eq:drt_change} in each phase against the first spectrum of the phase, on the characteristic frequency $f = 1/(2\pi\tau)$ within the measured frequencies. In panel (e), the electrolysis and fuel-cell spectra are each referred to their own first spectrum. Each panel has its own colour scale. \textbf{(g)}~$R_s$ and $R_{pol}$ estimated from each spectrum over the campaign, with the phases (a)--(f) shaded. In (e), the fuel-cell spectra have about twice the polarisation resistance of the electrolysis spectra.}
    \label{fig:drt_evolution_tug}
\end{figure}

\figurename~\ref{fig:drt_evolution_tug} shows the change of the predicted \gls{drt}~\eqref{eq:drt_change} in each phase, against the first spectrum of the phase.
In P5, the electrolysis and fuel-cell spectra are each referred to their own first spectrum.
In every phase, the \gls{drt} changes mainly between 1 and 3~Hz.
In P5, it changes with every switch between electrolysis and fuel-cell operation, near 2~Hz and near 500~Hz.
These are the bands in which the \gls{drt} of the \gls{cnn} baseline changes~\citep[Figure~11]{gorenc2026cnn}.
$R_s$ is not part of the \gls{drt}, so the ohmic ageing appears in $R_s$ (\figurename~\ref{fig:drt_evolution_tug}g).
$R_s$ rises from 29.5 to 46.3~m$\Omega$ over the campaign.
It rises fastest in P6, by about 16~m$\Omega$ per 1000~h, and in P4, by about 11~m$\Omega$ per 1000~h.
$R_{pol}$ stays nearly constant within each phase.
In P5, it alternates between about 19~m$\Omega$ in electrolysis and 42~m$\Omega$ in fuel-cell operation.

\begin{figure}[H]
    \centering
    \includegraphics{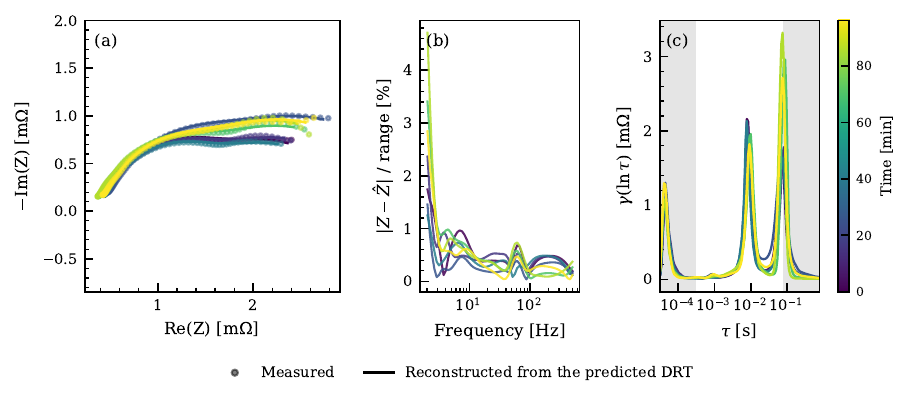}
    \caption{Zero-shot reconstruction on the \gls{pem} fuel cell humidity study~\cite{stepancic2019fault}. \textbf{(a)}~Measured (markers) and reconstructed (lines) Nyquist plot of the first spectrum of each of the seven humidity blocks, coloured by time. \textbf{(b)}~Range-normalised residual $|Z - \hat{Z}|$ vs. frequency. \textbf{(c)}~Predicted \gls{drt} $\gamma(\ln\tau)$, shown one decade beyond the measured frequencies on each side. Grey: outside the measured frequencies.}
    \label{fig:eis_pem}
\end{figure}

\paragraph{PEM fuel cell humidity study}
\figurename~\ref{fig:eis_pem} shows the zero-shot reconstruction of the first spectrum of each humidity block.
The residual is largest at the lowest frequencies, from 2 to 3~Hz.
The predicted \gls{drt} has its main peak near 0.01~s in every block.
It rises towards the long-$\tau$ end of the window, where the used frequencies stop at 2~Hz.

\begin{figure}[H]
    \centering
    \includegraphics{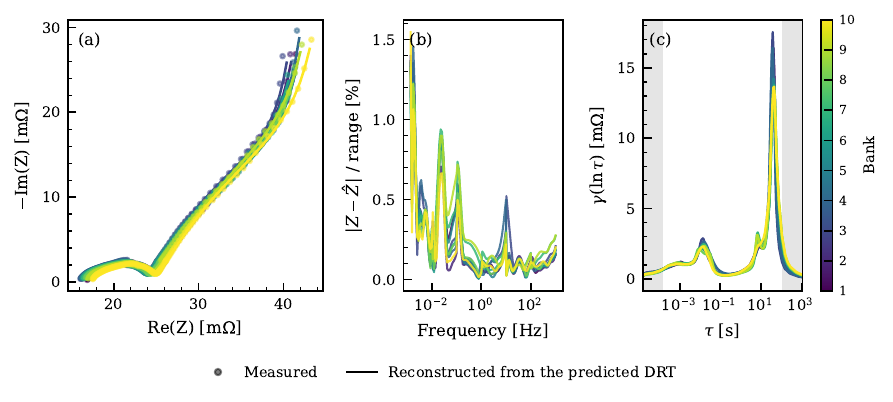}
    \caption{Zero-shot reconstruction on the battery pack. \textbf{(a)}~Measured (markers) and reconstructed (lines) Nyquist plot of one cell of each of the 10 banks, coloured by bank. \textbf{(b)}~Range-normalised residual $|Z - \hat{Z}|$ vs. frequency. \textbf{(c)}~Predicted \gls{drt} $\gamma(\ln\tau)$ of the same cells, shown one decade beyond the measured frequencies on each side. Grey: outside the measured frequencies.}
    \label{fig:eis_battery}
\end{figure}

\paragraph{Battery pack}
\figurename~\ref{fig:eis_battery} shows the zero-shot reconstruction of one cell of each bank.
Both the high-frequency arc and the low-frequency diffusion branch are reconstructed down to 1.4~mHz.
The residual is largest at the lowest frequencies, up to about 1.5\,\% of the range.
The predicted \gls{drt} has a small peak near 0.01~s and its main peak near 40~s, from the diffusion branch.
Two cells also show a peak near 7~s.

\tablename~\ref{tab:rmse_comparison} reports the range-normalised reconstruction error on the five datasets.
The zero-shot transformer reaches 0.16 to 0.56\,\%.
On the three datasets with a published \gls{cnn} result, this is lower than the error of the \gls{cnn}s fitted to each dataset, 0.29 to 1.06\,\%.

\begin{table}[H]
    \centering
    \begin{tabular}{lcc}
        \toprule
        \textbf{Dataset} & \textbf{CNN, dataset-specific fit [\%]} & \textbf{Transformer, zero-shot [\%]} \\
        \midrule
\gls{sofc} stack monitoring & 0.291 & 0.156 \\
Operating condition study & 1.062 & 0.556 \\
Multi-regime degradation & 0.451 & 0.434 \\
\gls{pem} fuel cell humidity study & -- & 0.486 \\
Battery pack & -- & 0.200 \\
\bottomrule
     \end{tabular}
    \caption{Range-normalised reconstruction RMSE (R-RMSE). The \gls{cnn} baseline~\cite{gorenc2026cnn} trains a dedicated network per dataset (direct fit to the measured data). The proposed transformer uses a single pretrained model evaluated zero-shot, with no access to any of these datasets during training. \gls{sofc} stack: without the corrupted spectrum 239. The \gls{cnn} value for the operating conditions was computed on a different preprocessing of the same measurements. The \gls{cnn} baseline has no result for the \gls{pem} and battery datasets. The R-RMSE measures how well the spectrum is reproduced, not the accuracy of the \gls{drt}, which is unknown for measured data.}
    \label{tab:rmse_comparison}
\end{table}

One pretrained model transfers to five experimental datasets without fine-tuning.
Its reconstruction error is lower than that of the \gls{cnn}s fitted to each dataset.
Its latent distance changes at the annotated events and phase changes.
It follows the shape of the normalised spectrum, so it misses the early drift associated with $R_s$.
$R_s$ and $R_{pol}$ are estimated by the normalisation and remain available next to the latent distance.

\section{Conclusions}
\label{sec:conclusions}

A single pretrained transformer estimates the \gls{drt} from \gls{eis} spectra of any length and on any frequency grid.
It was trained only on synthetic spectra with analytical ground truth.
Applied without fine-tuning to five experimental datasets, from \gls{sofc}, \gls{soec}, \gls{pem} and battery systems, it reconstructs the measured spectra with a range-normalised error of 0.16 to 0.56\,\%.
On the three datasets with a published result, this is lower than the error of the \gls{cnn}s fitted to each dataset, 0.29 to 1.06\,\%.

The encoder output is a vector of fixed size for any frequency grid.
Its distance to a reference spectrum changes at the operational events and phase changes of the long-term campaigns.
The change of the predicted \gls{drt} over time shows at which frequencies a change arises.
In the \gls{sofc} stack campaign, the first H$_2$ shortage moves the main \gls{drt} peak to lower frequencies and raises $R_{pol}$, and neither returns to its earlier value.
The latent vector is computed from the normalised spectrum, so it follows changes in the shape of the spectrum, not in $R_s$ and $R_{pol}$.
It therefore misses the early drift of the multi-regime campaign, which is dominated by $R_s$.
Both resistances are estimated by the normalisation and can be reported next to the latent distance.

On synthetic spectra, the \gls{drt} error grows with the number of elements, by a factor of about 9 from one to nine elements in the ZARC form and about 60 in the mixed form.
Two equal ZARC elements with $\alpha \geq 0.9$ are resolved from a gap of 0.4 to 0.5 decades, depending on the noise.
A small process next to a dominant one is the hardest case.
At every element count, the \gls{drt} error of the model is lower than that of a Tikhonov \gls{drt} with its best fixed regularisation, and the model resolves closer pairs of sharp peaks.
Only a small process next to a dominant one is resolved from a smaller gap by the Tikhonov \gls{drt}.
The results do not depend on the exact values of the loss constants.
None of the ten constants changes any output beyond the variation between seeds when it is changed tenfold.

The number of elements is not an output of the model, but it can be read from the predicted \gls{drt}.
A decomposition into ZARC components gives the count together with $\tau_k$, $\alpha_k$ and $R_k$ of every element.
Where elements are closer than about half a decade, the noise of the spectrum limits every readout.
A circuit fit to the noisy spectrum recovers the count in 32\,\% of the test spectra, and the decomposition of the predicted \gls{drt} in 30\,\%.
On noise-free input, the model does not sharpen its estimate, although the spectrum would allow it.

\section*{Code and Data Availability}
The trained model is available at \url{https://huggingface.co/pavleb/eis-drt-transformer}.
The code is available at \url{https://repo.ijs.si/pboskoski/eis-drt-transformer}.

\section*{Acknowledgment}
The authors express sincere gratitude for the support received for the project ``Probabilistic and explainable data-driven modelling of solid-oxide systems'' jointly financed by the Slovenian Research and Innovation Agency (ARIS) (project number J2-4452), and the Austrian Science Fund (FWF) (project number I 6251-N).
The authors also acknowledge the financial support of the Slovenian Research and Innovation Agency through the research programme P2-0001.

\appendix
\section{Loss-Weight Sensitivity}
\label{app:sensitivity}
Table~\ref{tab:sensitivity} lists the results of the sensitivity study of Section~\ref{sec:loss_weights}.
The variant $k = 20$ was trained with five seeds instead of three, which gives 65 runs of 4 epochs each.
For each variant and output, Welch's t-test compares the logarithm of the output over the seeds of the variant with that over the six seeds of the used model.
The Holm correction keeps the probability of any false finding over all 168 tests, 21 variants times 8 outputs, at 5\,\%.
A variant counts as different in an output only if its adjusted $p$ is below 0.05.
This criterion was fixed before the additional seeds were trained.
The eight outputs are the \gls{drt} error on the test sets, the relative \gls{eis} residual on the test and the selection sets, and the area error on the selection sets, each in the mixed and the ZARC form.
The smallest adjusted $p$ is 0.12, for $c_{KL} \times 0.1$. Its residual on the mixed selection set is 1.19 times that of the used model, with a 95\,\% confidence interval from 1.11 to 1.27.
Before the correction, 12 of the 168 tests give $p < 0.05$, close to the eight expected by chance.
The typical 95\,\% confidence interval of a ratio extends from 0.98 to 1.04 for the \gls{drt} error of the mixed form and from 0.74 to 1.32 for the area error of the ZARC form.
For each run, an output is its median over a test set. Each value is the geometric mean of this output over the seeds of a variant, divided by the geometric mean over the six seeds of the used model.
The residual is the relative \gls{eis} residual of the refitted spectrum.
The area error is the absolute error of the \gls{drt} area.
The last row gives, for each output, the smallest $p$ over all variants after the Holm correction. All are above 0.05, so no value differs from the used model.

In the ablation of the \gls{eis} term (Section~\ref{sec:ablation_eis}), the six seeds with $c_{EIS} = 0$ were compared with the six seeds of the used model by the same test.
The means do not differ, with $p \geq 0.43$ for all eight outputs.
The larger spread without the \gls{eis} term comes mainly from single seeds. One of them has 1.88 times the mean residual of the used model on the ZARC test set.
With six seeds, the difference in spread is not significant (Levene's test, $p \geq 0.27$).

\begin{table}[h]
    \centering
    \footnotesize
    \linespread{1}\selectfont   %
    \caption{Outputs of the sensitivity variants relative to the used model, as ratios of geometric means over the seeds.}
    \label{tab:sensitivity}
    \begin{tabular}{lcccccccc}
        \toprule
         & \multicolumn{2}{c}{\gls{drt} error (test)} & \multicolumn{2}{c}{residual (test)} & \multicolumn{2}{c}{residual (selection)} & \multicolumn{2}{c}{area error (selection)} \\
        \cmidrule(lr){2-3} \cmidrule(lr){4-5} \cmidrule(lr){6-7} \cmidrule(lr){8-9}
        Variant & mixed & ZARC & mixed & ZARC & mixed & ZARC & mixed & ZARC \\
        \midrule
$c_{SE}$ $\times\,0.1$ & 1.02 & 1.04 & 1.00 & 1.03 & 1.01 & 1.06 & 0.97 & 0.96 \\
$c_{SE}$ $\times\,10$ & 1.02 & 1.06 & 1.04 & 0.92 & 1.19 & 1.14 & 1.07 & 1.04 \\
$c_{MSE}$ $\times\,0.1$ & 1.00 & 0.98 & 0.95 & 0.93 & 0.98 & 0.99 & 0.95 & 0.90 \\
$c_{MSE}$ $\times\,10$ & 1.02 & 1.05 & 1.05 & 0.92 & 1.16 & 1.12 & 1.12 & 1.18 \\
$c_{grad}$ $\times\,0.1$ & 1.02 & 1.09 & 1.10 & 1.08 & 1.11 & 1.12 & 1.11 & 1.13 \\
$c_{grad}$ $\times\,10$ & 1.00 & 0.94 & 1.12 & 1.20 & 1.09 & 1.14 & 1.02 & 0.97 \\
$c_{height}$ $\times\,0.1$ & 1.01 & 1.04 & 0.99 & 0.99 & 0.97 & 0.99 & 0.99 & 0.98 \\
$c_{height}$ $\times\,10$ & 1.03 & 1.02 & 0.98 & 0.91 & 1.07 & 1.07 & 1.04 & 1.05 \\
$c_{KL}$ $\times\,0.1$ & 1.05 & 1.11 & 1.09 & 1.03 & 1.19 & 1.25 & 1.09 & 1.08 \\
$c_{KL}$ $\times\,10$ & 1.00 & 1.00 & 1.09 & 1.15 & 1.03 & 1.05 & 1.05 & 1.07 \\
$c_{EIS}$ $\times\,0.1$ & 0.99 & 0.98 & 0.93 & 0.86 & 1.01 & 1.02 & 0.96 & 0.92 \\
$c_{EIS}$ $\times\,10$ & 1.03 & 1.09 & 1.02 & 1.05 & 1.05 & 1.06 & 1.09 & 1.13 \\
$g$ $\times\,0.1$ & 1.01 & 0.95 & 1.02 & 1.00 & 1.05 & 1.08 & 1.01 & 0.99 \\
$g$ $\times\,10$ & 1.01 & 1.01 & 1.01 & 0.91 & 1.10 & 1.06 & 1.10 & 1.13 \\
$\beta$ $\times\,0.1$ & 1.00 & 0.91 & 0.96 & 0.90 & 0.98 & 0.96 & 0.96 & 0.89 \\
$\beta$ $\times\,10$ & 1.01 & 1.00 & 1.10 & 1.04 & 1.15 & 1.20 & 1.07 & 1.03 \\
$k = 1$ & 0.99 & 0.98 & 0.95 & 0.85 & 1.01 & 0.99 & 0.98 & 0.93 \\
$k = 20$ & 1.01 & 1.00 & 0.99 & 0.93 & 1.02 & 1.00 & 0.94 & 0.88 \\
$k = 50$ & 1.00 & 0.95 & 1.01 & 1.02 & 1.02 & 1.04 & 1.01 & 1.00 \\
$T_w = 0$ & 1.00 & 0.94 & 1.08 & 1.00 & 1.10 & 1.08 & 1.00 & 0.93 \\
$T_w = 5000$ & 1.00 & 0.96 & 0.95 & 0.94 & 1.04 & 1.08 & 1.04 & 1.06 \\
\midrule
smallest adjusted $p$ & 0.12 & 1.00 & 1.00 & 1.00 & 0.12 & 0.73 & 1.00 & 1.00 \\
\bottomrule
     \end{tabular}
\end{table}
\section{Number of Elements from the Model}
\label{app:element_count}

The model returns a \gls{drt}. The number of elements $K$ of the circuit behind it is not an output. It can be read
from the predicted \gls{drt} without further training. The \gls{drt} is written as a sum of bin-averaged ZARC
distributions, the same functions that define the training targets. Components are added one at a time. Each new
component starts at the largest residual, and all components are then refitted by bounded least squares
($\alpha_k$ within the generator range, $R_k \geq 0$). The count is the first $K$ after which one more component
lowers the squared residual by less than a share $\lambda$ of $\sum \gamma^2$. The share $\lambda = 10^{-3}$ is the
only tuned number. It was chosen on the selection grids. Besides the count, the fit gives $\tau_k$, $\alpha_k$
and $R_k$ of every component.

A count can only be read when neighbouring elements are separated. The separation of a spectrum is measured by its
smallest neighbour gap $\Delta = \min_k \left|\log_{10} \tau_{k+1}/\tau_k\right|$. In the held-out ZARC set,
$\Delta$ lies below 0.25 decade for most spectra with six or more elements. Two references bound the readout. The
first is the same decomposition applied to the true \gls{drt}. The second is a series of $K$ ZARC elements fitted
directly to the spectrum, with the same stopping rule and the residual relative to $|Z|$. It starts either from the
decomposition of the predicted \gls{drt} or from the decomposition of the true \gls{drt}.

\tablename~\ref{tab:element_count} lists the share of spectra with the exact count. The decomposition of the true
\gls{drt} recovers the count in 88\,\% of the spectra and in 80\,\% even below 0.25 decade. The noisy spectrum
supports much less. The circuit fit recovers 30\,\%, and 32\,\% when it starts from the true decomposition. It
fails below half a decade. Adding the missing element then lowers the residual by less than the noise does. The
decomposition of the predicted \gls{drt} reaches 30\,\% on the same spectra, the level the noisy spectrum
supports. A non-negative Tikhonov \gls{drt} of the spectrum, with its regularisation chosen on the selection grids
and decomposed in the same way, reaches 19\,\%. It falls short of the circuit fit only between one and two decades (59\,\% against 85\,\%). There it counts one
element too many in a third of the spectra, because the predicted \gls{drt} carries small side peaks between
well-separated elements. Below one decade the errors go the other way, and close elements merge. Over six
training seeds of the model its share lies between 27.6\,\% and 28.6\,\% on the full test set. On the two-ZARC
test of \figurename~\ref{fig:two_zarc_resolution}, the decomposition counts two elements from about the gap at
which the true \gls{drt} turns bimodal (0.4 decade at $\alpha = 0.8$), 0.1 to 0.2 decade earlier than two
separate maxima appear in the predicted \gls{drt}.

Without noise the spectrum holds more. The circuit fit to the noise-free spectrum recovers 57\,\% and 36\,\% below
0.25 decade. The model does not use this. Fed the noise-free spectrum, it reaches 33\,\%. As the noise of the input
falls from the level of the test set to zero, the circuit fit rises steadily from 30\,\% to 57\,\%, while the
model stays between 30\,\% and 33\,\%. Models fine-tuned on
spectra with ten and a hundred times less noise read fewer counts, not more (28\,\% and 26\,\% on noise-free
spectra, against 30\,\% for the used model on the full test set). Three times more noise does not help either
(29\,\%). Neither does a change of any loss weight of \ref{app:sensitivity} by a factor of ten in either direction
(26\,\% to 28\,\% on the noisy and 27\,\% to 29\,\% on the noise-free test spectra). The resolution of the model is therefore not set
by the noise level of its training.

The XGBoost regression on the decoder features reaches a similar overall share (30\,\% on the full test set), but
for a different reason. It learns the count distribution of the generator. The same regression applied to the exact true
\gls{drt} recovers only 33\,\%, against 88\,\% for the decomposition of that \gls{drt}. Its share therefore
reflects the regression, not the information held by its input. It is right for 89\,\% of single elements and for none
of the nine-element spectra, and it is worst where the count is visible in the spectrum (12--18\,\% between 0.5
and 2 decades). Against the number of maxima of the true \gls{drt}, it scores 15\,\%, while the decomposition of
the predicted \gls{drt} scores 46\,\% (88\,\% within one element).

The decoder state holds no count information beyond the \gls{drt}. A linear detector of element centres, trained on
the 128 decoder features of each $\tau$ bin, recovers the count in 20\,\% of the spectra. A detector on a window of
the predicted \gls{drt} alone reaches 16\,\%. Both merge neighbours closer than about one decade. Fine-tuning the
model with this detector as an additional output does not change either share. A classifier given the predicted
\gls{drt} and the gains of its decomposition reaches the same share as one given the decoder features (36\,\%
and 35\,\%).

\begin{figure}[h]
    \centering
    \includegraphics{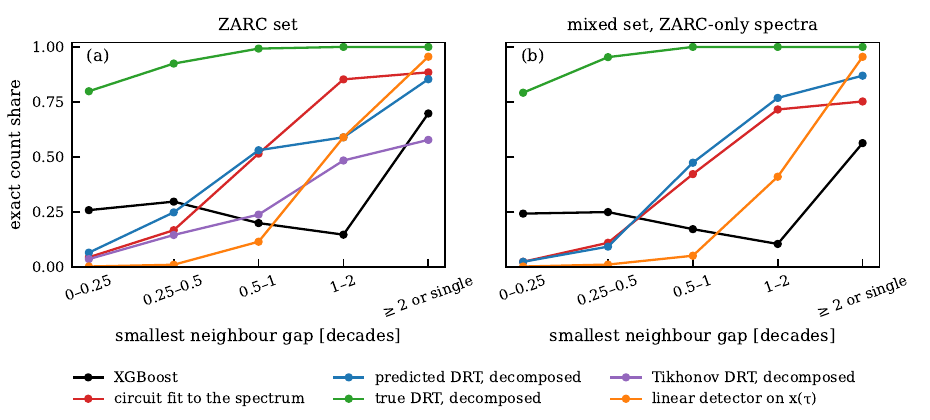}
    \caption{Share of spectra with the exact number of elements against the smallest neighbour gap, ZARC test set
    (a) and ZARC-only spectra of the mixed test set (b).}
    \label{fig:element_count}
\end{figure}

On the mixed test set, the count is harder to define. A Havriliak-Negami or Gerischer element needs several ZARC
components, and a transmissive Warburg element lies outside the basis. Even with a Havriliak-Negami basis, the
decomposition of the true \gls{drt} recovers only 47\,\% of the counts of mixed spectra, and the decomposition of
the predicted \gls{drt} 22\,\%. The results above therefore refer to the ZARC form. Panel (b) of
\figurename~\ref{fig:element_count} shows the ZARC-only spectra of the mixed test set.

\begin{table}[h]
\centering
\caption{Share of held-out ZARC spectra with the exact number of elements, by the smallest neighbour gap $\Delta$
(150 spectra per element count, the same spectra for every readout).}
\label{tab:element_count}
\begin{tabular}{lcccccc}
\toprule
Readout & all & \multicolumn{5}{c}{$\Delta$ [decades]} \\
 & & 0--0.25 & 0.25--0.5 & 0.5--1 & 1--2 & $\geq 2$ or $K = 1$ \\
\midrule
Decomposition of the true \gls{drt} & 0.88 & 0.80 & 0.92 & 0.99 & 1.00 & 1.00 \\
Circuit fit, noise-free spectrum & 0.57 & 0.36 & 0.56 & 0.80 & 0.91 & 0.96 \\
Circuit fit, start from the true \gls{drt} & 0.32 & 0.06 & 0.23 & 0.59 & 0.85 & 0.84 \\
Circuit fit, start from the predicted \gls{drt} & 0.30 & 0.05 & 0.17 & 0.52 & 0.85 & 0.88 \\
Decomposition of the predicted \gls{drt} & 0.30 & 0.07 & 0.25 & 0.53 & 0.59 & 0.85 \\
Same, noise-free spectrum as input & 0.33 & 0.10 & 0.34 & 0.54 & 0.58 & 0.84 \\
Decomposition of the Tikhonov \gls{drt} & 0.19 & 0.04 & 0.15 & 0.24 & 0.48 & 0.58 \\
XGBoost on the decoder features & 0.32 & 0.26 & 0.30 & 0.20 & 0.15 & 0.70 \\
\bottomrule
\end{tabular}
\end{table}

\bibliographystyle{elsarticle-num-names}

\end{document}